%% file: main.tex
\ifdefined\pdfminorversion\pdfminorversion=7\relax\fi
\documentclass{article}

\usepackage{microtype}
\usepackage{graphicx}
\usepackage{adjustbox}
\usepackage{subcaption}
\usepackage{booktabs}
\usepackage{multirow}
\usepackage{enumitem}
\usepackage{xurl}
\usepackage{hyperref}

\usepackage[preprint]{icml2027}
\hypersetup{pdfsubject={Preprint}}

\usepackage{amsmath,amssymb,mathtools,amsthm}
\usepackage[capitalize,noabbrev]{cleveref}

\graphicspath{{figures/}}
\newcommand{\paperFigureWidth}{\linewidth}
\newcommand{\paperTableStyle}[1][9pt]{\centering\small\setlength{\tabcolsep}{#1}}
\newcommand{\denseTableStyle}{\paperTableStyle[3pt]}
\newcommand{\fitTable}{\adjustbox{max width=\linewidth}}

\theoremstyle{plain}

\theoremstyle{definition}

\theoremstyle{remark}

\crefname{proposition}{Proposition}{Propositions}
\crefname{assumption}{Assumption}{Assumptions}
\providecommand{\AddToHook}[2]{}
\AddToHook{env/proposition/begin}{\crefalias{theorem}{proposition}}
\AddToHook{env/lemma/begin}{\crefalias{theorem}{lemma}}
\AddToHook{env/corollary/begin}{\crefalias{theorem}{corollary}}
\AddToHook{env/definition/begin}{\crefalias{theorem}{definition}}
\AddToHook{env/assumption/begin}{\crefalias{theorem}{assumption}}
\AddToHook{env/remark/begin}{\crefalias{theorem}{remark}}

\newcommand{\sys}{\textsc{FlashAdapter-KV}}
\newcommand{\paragraphhead}[1]{\noindent\textbf{#1.}\ }
\newcommand{\questionhead}[1]{\noindent\textbf{#1?}\ }

\icmltitlerunning{FlashAdapter-KV: Cross-Layer Latent Indexing for SSD-Based Sparse Attention Serving}

\begin{document}

\twocolumn[
\icmltitle{FlashAdapter-KV: Post-Training Cross-Layer Latent Indexing for\texorpdfstring{\\}{ }SSD-Based Sparse Attention Serving}

\begin{icmlauthorlist}
\icmlauthor{YongShun Wang}{xmu}
\icmlauthor{Yong Ma}{rapid}
\end{icmlauthorlist}

\icmlaffiliation{xmu}{Xiamen University, \href{mailto:wangyongshun38@gmail.com}{wangyongshun38@gmail.com}}
\icmlaffiliation{rapid}{Rapidai}
\icmlcorrespondingauthor{Yong Ma}{znsoft@163.com}

\icmlkeywords{Sparse Attention, KV Cache Offloading, NVMe SSD, Long-Context LLM Serving, Post-Training Distillation}

\vskip 0.3in
]

\printAffiliationsAndNotice{}

\begin{abstract}
\input{sections/00_abstract}
\end{abstract}

\input{sections/01_intro}
\input{sections/02_diagnosis}
\input{sections/03_method}
\input{sections/05_experiments}
\input{sections/06_related_work}
\input{sections/07_conclusion}
\label{rf:body_end}

\clearpage
\input{sections/08_statements}
\bibliography{references}
\bibliographystyle{icml2027}

\newpage
\appendix
\onecolumn
\input{sections/99_appendix}

\end{document}

%% file: sections/00_abstract.tex
For AI agents, the cost of storing key--value (KV) caches in GPU memory grows with both interaction history and request concurrency.
NVMe SSDs offer cheaper storage, but waiting for reads can stall decoding.
MFlashKV overlaps reads with computation by selecting pages early, relying on MiniMax-M4's native index branch and continued training.
However, when we adapt MFlashKV's shared page ranking to frozen Qwen3-8B with grouped-query attention (GQA), accuracy on RULER-32K MK3 drops from 92%
\% with full attention to 46%
\%.
We therefore introduce FlashAdapter-KV, a post-training framework that shares compact index keys across adjacent layers while letting each KV head select pages independently.
We calibrate the indexer on native keys and queries, then distill it on 50M tokens to select pages two layers ahead.
On frozen Qwen3-8B, its resident index uses 18%
~bytes per token per offloaded layer, less than 1\% of the original BF16 key cache.
At the same index cost as the baseline, FlashAdapter-KV raises MK3 accuracy from 46%
\% to 90%
\%, approaching the 92%
\% achieved by full attention.
Across 32K--128K contexts, it retains 95.1%
\% to 98.2%
\% of the full-attention average over 13 RULER tasks.
On Llama-3.1-8B-Instruct, it raises MK3 accuracy from 22%
\% to 96%
\% at 32K and from 0%
\% to 80%
\% at 64K.
At 128K and batch size eight, Qwen3-8B's BF16 KV cache alone requires 144%
~GiB, whereas FlashAdapter-KV runs on one RTX 6000D with 29.71%
~GiB of peak GPU memory.
With identical page selections, asynchronous scheduling cuts compute-stream wait from 102.73%
~to 9.83%
~ms per step and yields 3.18%
$\times$ the throughput of synchronous retrieval.

%% file: sections/01_intro.tex
\section{Introduction}

A coding agent may need a test result from many turns ago. At any one step, attention can concentrate on a few historical tokens. Query-aware sparse attention selects a small set of key--value (KV) blocks per query \citep{tang2024quest}. This reduces computation and memory traffic, yet the selected blocks change across steps and turns. To serve future queries, the system must retain the full KV history. On Qwen3-8B \citep{yang2025qwen3}, BF16 KV alone requires 18%
~GiB per 128K sequence, or 144%
~GiB for eight concurrent sequences.

Systems can cache hot blocks on the GPU and keep the full history in host DRAM \citep{xie2026hisparse,liu2026echo}. NVMe SSDs offer cheaper capacity, but fetching scattered blocks once the target query arrives puts random reads on the critical path. Janus \citep{he2026efficient} predicts reads during append prefill, then re-indexes to fetch missing blocks. Testing this schedule with 768 concurrent sessions, \citet{xu2026mflashkv} report that it spent 23.4%
\% of decoding time waiting for KV reads.

The index itself can become a bottleneck. Its size grows linearly with context length, and longer scans leave less time for SSD reads. At 1M tokens, \citet{xu2026mflashkv} report that a full index scan took 63%
\% of per-layer decode time at batch size 128, excluding I/O. With a 16K-token GPU cache for main KV, unpooled FP4 index keys accounted for 95%
\% of each request's GPU-resident KV memory.

\begin{figure*}[t]
\centering
\includegraphics[width=\paperFigureWidth]{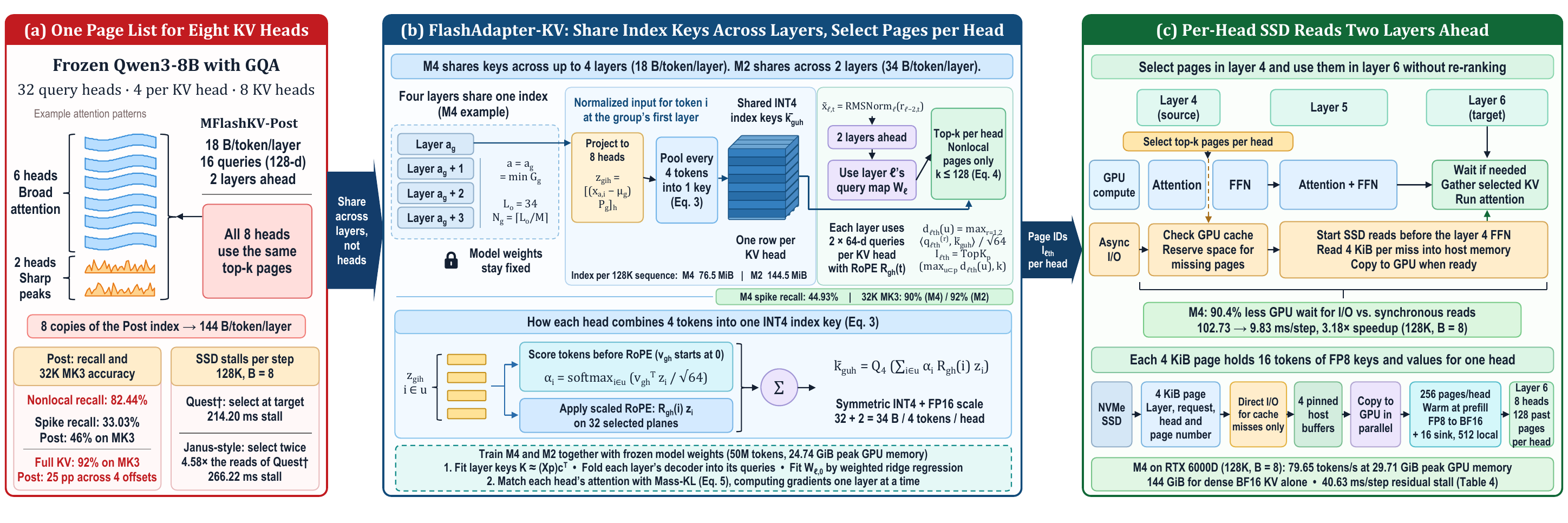}
\caption{\textbf{FlashAdapter-KV on frozen GQA.} (a) MFlashKV-Post gives all KV heads the same page list. (b) FA-KV shares index keys across layers and lets each KV head select its own pages. (c) Layer 4 selects pages for layer 6, so SSD reads can overlap computation. See \cref{app:nvme_details} for the two timing measures.}
\label{fig:overview}
\end{figure*}

MFlashKV \citep{xu2026mflashkv} uses continued training to adapt MiniMax-M4's native MSA2 indexer \citep{lai2026minimax} for \emph{final} selection two layers early, eliminating re-indexing and corrective reads. Its multi-query attention (MQA) shares one KV vector across 128 query heads. Its indexer shares one key head across 16 query heads to produce one ranking. Four-token pooling and FP4 storage further reduce the index to 18 bytes per token per layer.

However, many existing LLMs use grouped-query attention (GQA), where distinct groups of query heads maintain separate KV representations \citep{ainslie2023gqa}. For practitioners deploying pretrained models, changing the attention architecture or resuming large-scale training is often impractical. Model developers may also wish to retain the representational capacity of multiple KV heads.

This raises a practical question: \emph{With the original GQA architecture and weights fixed, can we select blocks early enough to overlap SSD reads, keep the index within 18 bytes per token per offloaded layer, and preserve exact retrieval accuracy?}

We first adapt MFlashKV to frozen Qwen3-8B. Our baseline, \emph{MFlashKV-Post} (Post), learns one early ranking per layer for all eight KV heads. It captures 82.44%
\% of nonlocal attention mass on held-out text. Yet on RULER-32K MK3, a multi-key retrieval task \citep{hsieh2025ruler}, accuracy drops from 92%
\% with full attention to 46%
\% with Post.

A shared ranking can crowd out pages essential to one head. Replicating Post's full index across eight heads would raise its cost from 18%
~to 144%
~bytes per token per offloaded layer. We propose \mbox{\sys{}} (FA-KV) to \emph{share index keys across layers while preserving head-specific retrieval decisions} \citep{wang2026latentindex} (\cref{fig:overview}). Each layer ranks the shared keys with its own queries.

At the same 18-byte budget, FA-KV reaches 90%
\% on MK3 with nearly unchanged aggregate recall (82.13%
\%). On held-out text, we identify eight head--layer pairs with large recall gaps between Post and an oracle. Replacing FA-KV's page choices with Post's at these positions lowers accuracy to 74%
\%. The same substitution at randomly chosen alternative heads in those layers yields 90.6%
\% on average (\cref{tab:controls}).

Our contributions are:
\begin{itemize}[leftmargin=*,itemsep=2pt]
\item \textbf{Head-preserving cross-layer indexing.} We amortize compact INT4 index keys across adjacent layers while scoring them per KV head with layer-specific queries two layers ahead, preserving head-independent selection within 18~bytes per token per layer.
\item \textbf{Calibration-guided post-training for frozen GQA.} Without a native index branch or backbone updates, we calibrate shared keys and early queries in closed form---folding layer decoders into queries---and jointly distill the adapter on 50M tokens one layer graph at a time.
\item \textbf{Head-granular SSD execution.} We align GPU caching and 4\,KiB asynchronous \texttt{O\_DIRECT} reads to individual KV-head pages, committing final miss batches early so reads overlap preceding layer computation without re-indexing.
\end{itemize}

At 128K context and batch size eight, FA-KV sustains 79.65%
~tokens/s on one RTX 6000D with 29.71%
~GiB of peak GPU memory. In paired runs with identical read sets, asynchronous retrieval cuts compute-stream wait from 102.73%
~to 9.83%
~ms per step and delivers 3.18%
$\times$ the throughput of synchronous reads.

%% file: sections/02_diagnosis.tex
\section{Adapting MFlashKV to Frozen GQA}
\label{sec:diagnosis}

MFlashKV adapts a native index branch in MiniMax-M4 via two-stage continued training \citep{xu2026mflashkv}. To bring its early selection to frozen Qwen3-8B without backbone updates, we attach a trainable indexer, \emph{MFlashKV-Post} (Post), preserving $H_q=32$ query heads and $H_{\rm kv}=8$ KV heads ($G=4$ queries per KV head; \citealp{ainslie2023gqa}).

\begin{figure*}[t]
\centering
\includegraphics[width=\paperFigureWidth]{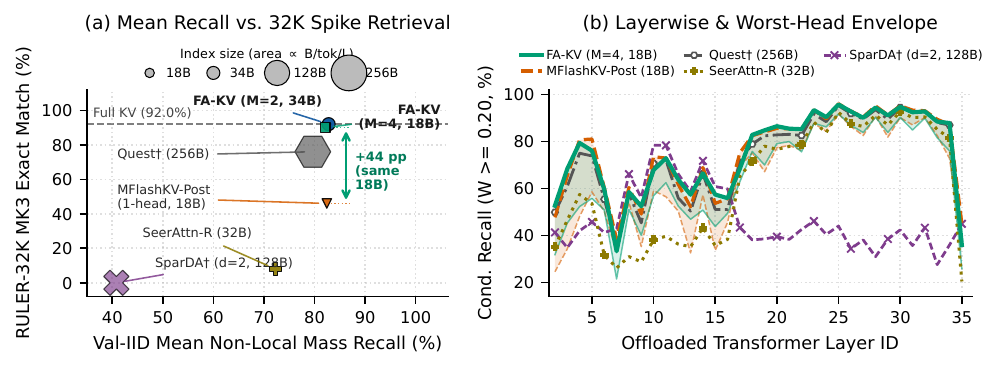}
\caption{\textbf{Similar average recall, different answers.} (a) Each point compares nonlocal mass recall on held-out text with exact retrieval on RULER-32K MK3. Marker area encodes index size. (b) Layer profiles show how conditional recall varies across depth and heads. The lower envelope follows the weakest head at each layer; the Spike column in \cref{tab:main_longctx} follows heads selected by the oracle.}
\label{fig:diagnosis}
\end{figure*}

\subsection{MFlashKV-Post}

\questionhead{What must be selected early}
We keep layers 0 and 1 dense on the GPU. In the $L_o=34$ offloaded layers (layers 2--35), the first 16 sink tokens and a 512-token rolling local window stay resident \citep{xiao2024efficient}, while earlier history is partitioned into 16-token pages. At decode step $t$, each KV head attends to the resident tokens plus up to $k=128$ nonlocal pages.

Same-layer selection leaves SSD reads on the critical path, whereas one-layer lookahead omits a preceding feed-forward network (FFN) to hide indexing. Following MFlashKV's 2-M schedule, we commit final page IDs for layer $\ell$ right after attention in layer $\ell-2$ from the pre-FFN residual $r_{\ell-2,t}$, taking
\begin{equation}
 \tilde x_{\ell,t}=\operatorname{RMSNorm}_{\ell}(r_{\ell-2,t}),
 \label{eq:early}
\end{equation}
via layer $\ell$'s attention-input norm. This leaves $\mathrm{FFN}_{\ell-2}$ and layer $\ell-1$ to overlap selection and SSD reads; layer $\ell$ computes native Q, K and V and consumes the fetched pages directly.

\paragraphhead{One shared index per layer}
At historical position $i$, a layer-specific projection maps $\tilde x_{\ell,i}$ to one 128-dimensional index key. To keep rotary phase oscillations from perturbing a static pooling vector, a learned probe scores unrotated keys within each four-token sub-block $u$ into softmax weights that average the RoPE-rotated keys. Storing $\bar k_{\ell,u}$ in symmetric INT4 with one FP16 scale per 32 coordinates (64 payload plus eight scale bytes per four tokens) costs 18 bytes per token per layer, matching MFlashKV's FP4 index. Since keys and queries project from $\tilde x_{\ell,\cdot}$, each offloaded layer keeps its own index bank.

\paragraphhead{From 16 queries to one page list}
A second projection maps $\tilde x_{\ell,t}$ to 16 rotated queries $q_{\ell,t}^{(r)}$, scoring page $p$ by the maximum match over its four sub-blocks:
\begin{equation}
 S^{\rm Post}_{\ell,t}(p)=
 \max_{u\subset p,\,1\le r\le16}
 \langle q_{\ell,t}^{(r)},\bar k_{\ell,u}\rangle / \sqrt{128} .
 \label{eq:post}
\end{equation}
Post selects one top-$k$ list fetched by all eight KV heads. Without a pre-pooling branch, we initialize projections randomly, seed the probe with the first-batch query mean (controls in \cref{sec:controls}), and distill on 50M tokens against head-averaged mass (\cref{sec:training}).

\subsection{The cost of sharing page positions}
\label{sec:sharing_cost}

Even an ideal selector is constrained by a shared list. At a fixed layer and step, let $s_h(p)$ be dense page mass averaged over the $G=4$ query heads of KV head $h$. Any single $k$-page set $S$ satisfies $\max_{|S|=k}\sum_h\sum_{p\in S}s_h(p)\le \sum_h\max_{|S_h|=k}\sum_{p\in S_h}s_h(p)$, with equality only if one set maximizes every head simultaneously. When KV heads target distinct positions \citep{xiao2025duoattention,zhang2026lost}, admitting a page for one head consumes a slot across all eight.

\questionhead{Which heads lose coverage}
On held-out text, nonlocal recall (NL) is the fraction of nonlocal mass captured across layers, steps and heads. For layer $\ell$ and head $h$, conditional recall $R_{\ell,h}$ averages the fraction of nonlocal mass captured at steps where nonlocal mass summed over the four query heads reaches $1/5$. With $h_\ell^*=\arg\max_h R_{\ell,h}^{\rm oracle}$ denoting the highest-oracle-recall head in layer $\ell$, we define \emph{spike recall} as $\min_{\ell\in\{2,\dots,35\}} R_{\ell,h_\ell^*}$ (\cref{app:training}).

At the same 18-byte budget, Post and head-specific FA-KV M4 (\cref{sec:method}) capture nearly identical overall nonlocal mass (82.44%
\% vs.\ 82.13%
\%), yet spike recall rises from 33.03%
\% to 44.93%
\% and 32K MK3 jumps by 44%
~pp (\cref{fig:diagnosis}; swaps in \cref{tab:controls}). Replicating Post's index eightfold would cost 144%
~bytes per token per layer; instead, we share index keys across layers.

%% file: sections/03_method.tex
\section{FlashAdapter-KV}
\label{sec:method}

Index keys persist in GPU memory across steps; queries last one step. Sharing keys across layers saves memory while each layer's queries still select pages independently for each KV head.

\subsection{Head-preserving cross-layer indexing}
\label{sec:indexing}

\paragraphhead{Group-shared per-head latent keys}
We partition the $L_o=34$ offloaded layers into $N_g=\lceil L_o/M\rceil$ groups $\mathcal G_g$ of at most $M$ layers with anchor $a_g=\min\mathcal G_g$. Given normalized anchor input $x_{a_g,i}$ and its calibration mean $\mu_g$, centering removes channel offsets before quantization, and $P_g$ maps each token to eight 64-dimensional latent keys $z_{gih}=[(x_{a_g,i}-\mu_g)P_g]_h\in\mathbb R^{64}$. Each slice of $P_g$ reads the full hidden state; only index keys are shared across $\mathcal G_g$, while native keys and values stay distinct per layer and head.

\paragraphhead{Four-token soft-probe pooling}
For each group and head we select 32 rotary frequency planes with scaled RoPE operator $R_{gh}(i)$ \citep{su2024roformer,peng2024yarn}. Within each four-token sub-block $u$, a zero-initialized probe $v_{gh}$ scores unrotated latents and pools rotated vectors (omitting $g,h$ on the right):
\begin{equation}
 \bar k_{guh}=Q_4\!\left(\sum_{i\in u}\operatorname{softmax}_{i\in u}\!\left(\frac{v^\top z_i}{\sqrt{64}}\right) R(i)z_i\right),
 \label{eq:pool}
\end{equation}
where $Q_4$ quantizes to symmetric INT4 with one FP16 scale per vector. Zero initialization gives uniform initial weights without phase bias. Anchors index the prompt at prefill and append one entry per four new tokens.

\paragraphhead{Layer-specific multi-query scoring at 2-M}
All complete nonlocal pages are already indexed, even for the anchor $\ell=a_g$. Since each KV head serves $G=4$ query heads, $W_\ell$ maps $\tilde x_{\ell,t}$ (\cref{eq:early}) to $m=2$ width-64 queries per KV head at zero key-storage cost. With $q_{\ell th}^{(r)}$ ($r\in\{1,2\}$) rotated by $R_{gh}(t)$, we score sub-blocks by $d_{\ell th}(u)=\max_{r\in\{1,2\}}\langle q_{\ell th}^{(r)},\bar k_{guh}\rangle/\sqrt{64}$ and pages by $S_{\ell th}(p)=\max_{u\subset p}d_{\ell th}(u)$, selecting top-$k$ nonlocal pages per KV head:
\begin{equation}
 I_{\ell th}=\operatorname{TopK}_{p\in\mathcal P_t}\!\big(\max_{u\subset p}d_{\ell th}(u),\,k\big).
 \label{eq:score}
\end{equation}
Post pools all 16 queries into one list (\cref{eq:post}); FA-KV ranks pages separately for each pair.

\paragraphhead{Resident index footprint}
Each four-token sub-block stores 32 INT4 payload bytes and two scale bytes per head (68%
~bytes per token per layer unshared). Amortized across $N_g$ banks over $L_o$ offloaded layers, the resident cost is $b(M)=N_g H_{\rm kv}(32+2)/(4L_o)$: $b(4)=18$ bytes for $M=4$ (M4, eight four-layer groups and one two-layer group, matching Post) and $b(2)=34$ bytes for $M=2$ (M2, 17 groups). At 128K context, these banks use 76.5%
~and 144.5%
~MiB per sequence, with adapter weights shared across requests.

\subsection{Calibration-guided post-training}
\label{sec:training}

Without a native index branch, post-training on a frozen backbone must align one anchor representation with $M$ layers' native keys and predict layer-$\ell$ queries from layer-$(\ell-2)$ residuals. We calibrate both maps in closed form, then jointly distill on 50M tokens.

\paragraphhead{Closed-form key and query calibration}
For each group and head, we keep the 32 rotary planes with largest group-summed product of query energy and key variance. Viewing each plane as one complex coordinate, let $X$ stack centered anchor inputs and $K$ stack centered pre-RoPE native keys (post-key RMSNorm), one column per layer in $\mathcal G_g$. Complex reduced-rank regression fits the rank-one map $K\approx (Xp)c^\top$, initializing $P_{g,0}$ from $p$. Since complex multiplication commutes with planar RoPE, each layer's complex decoder $c_\ell$ folds into its query side \citep{wang2026latentindex}, avoiding key reconstruction (\cref{app:proofs}).

On the query side, we linearize per-head query RMSNorm around its calibration mean, fold the transposed decoder into the $G=4$ query projections of head $h$, and cosine-cluster them into two directions $U$ ($y_t=x_{\ell,t}U$). We fit $W_{\ell,0}=\arg\min_W \sum_t \omega_t\Vert{}\tilde x_{\ell,t}W-y_t\Vert{}_2^2 + \lambda\Vert{}W-U\Vert{}_F^2$ via weighted ridge regression, where $\omega_t$ weights steps by head $h$'s dense nonlocal mass (\cref{app:proofs}).

\paragraphhead{Head-specific distillation with single-layer graphs}
We distill on 50M tokens in 8K sequences with position-skipped rotary offsets up to 128K \citep{dai2026position}. At sampled step $t$, let $A_{\ell thu}$ be dense attention over sub-block $u$ averaged across the $G=4$ query heads of KV head $h$, and $p_{\ell thu}=\operatorname{softmax}_{u\in\mathcal H_t}(d_{\ell th}(u))$ over nonlocal sub-blocks $\mathcal H_t$. Keeping $A_{\ell thu}$ unnormalized downweights locally dominated steps. Our mass-weighted loss (Mass-KL) is
\begin{align}
 \mathcal L={}&-G\,\mathbb E_{\ell,t,h}\sum_{u\in\mathcal H_t} A_{\ell thu}\log p_{\ell thu}
 \nonumber\\
 &+\eta\Bigl(\frac{1}{L_o}\sum_\ell {\rm mse}(W_\ell-W_{\ell,0})
 \nonumber\\
 &\qquad+\frac{1}{N_g}\sum_g {\rm mse}(P_g-P_{g,0})\Bigr),
 \label{eq:mass}
\end{align}
with $\eta=10^{-4}$ and $\mathrm{mse}$ the mean over squared entries; $G$ restores the sum over query heads (Post uses $H_{\rm kv}^{-1}\sum_h A_{\ell thu}$, unit factor and $\eta=0$). To avoid an $M$-layer encoder graph, we treat the quantized bank as a detached leaf during per-layer query backprop, accumulate key gradients across $\mathcal G_g$, and recompute the encoder once at group end in 4,096-token chunks with straight-through INT4 estimation (\cref{app:proofs}).

\input{tables/tab1_longctx}

\subsection{Head-granular SSD execution}
\label{sec:system}

\paragraphhead{4\,KiB per-head pages and cache warm-up}
Unlike shared MQA blocks \citep{xu2026mflashkv}, each logical page $(\ell,\text{request},h,p)$ packs one head's FP8 K and V into $2\times16\times128=4{,}096$ bytes. Heads selecting the same position address distinct blocks. Only misses trigger reads. Dense prefill writes offloaded KV to SSD, builds the INT4 index, and warms a 256-page GPU LRU cache per (request, layer, head) from the final 512 prompt tokens. The 512-step timing runs keep all generated KV in the local window. For longer runs the writer queues each new 16-token block as it fills.

\paragraphhead{Early submission and consumption-time wait}
After attention at $j$, we form queries for $\ell=j+2$. Triton fuses INT4 unpacking, query rotation and page scoring; a separate top-$k$ selects pages (\cref{alg:serve}). A C++ LRU manager maps hits and reserves slots for misses. Before $\mathrm{FFN}_j$, the runtime submits misses via \texttt{O\_DIRECT} to pinned buffer $\ell\bmod 4$. Reads overlap $\mathrm{FFN}_j$ and layer $j+1$. After launching $\mathrm{FFN}_{\ell-1}$ we poll for layer $\ell$ and start the host-to-GPU copy if ready. Before attention, layer $\ell$ completes outstanding transfers, installs the blocks and gathers the selected KV in BF16 for GQA without re-indexing.

Post shares this runtime while broadcasting one top-$k$ list across heads. Both activate $8\times128$ nonlocal blocks (4\,MiB) per request and layer, with SSD traffic set by cache misses. Waiting right after submission under identical FA-KV choices isolates the scheduling gain.

%% file: tables/tab1_longctx.tex
\begin{table*}[t]
\paperTableStyle
\caption{\textbf{Long-context quality on frozen Qwen3-8B.} Lead gives the selection point; 2-M uses the post-attention residual two layers earlier. Bytes are per token per offloaded layer. NL and Spike measure recall (\cref{sec:diagnosis}). Avg denotes the 13-task RULER mean or the 16-dataset LongBench (LB) mean. PG-19 uses 128K context. Bold and underline mark the two best sparse scores per column.}
\label{tab:main_longctx}
\fitTable{%
\begin{tabular}{@{}llrrrrrrrrrr@{}}\toprule
 & & & \multicolumn{2}{c}{Recall (\%)} & \multicolumn{2}{c}{32K} & \multicolumn{2}{c}{64K} & 128K & LB & PG-19\\\cmidrule(lr){4-5}\cmidrule(lr){6-7}\cmidrule(lr){8-9}Method & Lead & Bytes & NL & Spike & Avg & MK3 & Avg & MK3 & Avg & Avg & PPL$\downarrow$\\\midrule
Full KV & Dense & -- & 100.00 %
 & -- & 88.91 %
 & 92 %
 & 75.03 %
 & 16 %
 & 71.18 %
 & 46.91 %
 & 15.63 %
\\
Oracle & Same & -- & 87.83 %
 & 68.00 %
 & 89.04 %
 & 96 %
 & 75.17 %
 & 18 %
 & 70.16 %
 & 46.98 %
 & 17.25 %
\\
\midrule
Quest$^\dagger$ & Same & 256 %
 & 79.67 %
 & 25.42 %
 & 86.89 %
 & 76 %
 & 69.62 %
 & 0 %
 & 60.65 %
 & \underline{47.05} %
 & 17.57 %
\\
Quest (unred.) & Same & 256 %
 & 82.31 %
 & \underline{45.77} %
 & 87.28 %
 & 80 %
 & 70.81 %
 & 2 %
 & 63.10 %
 & 46.98 %
 & \underline{17.34} %
\\
SeerAttention-R & Same & \underline{32} %
 & 72.29 %
 & 17.70 %
 & 65.91 %
 & 8 %
 & 48.73 %
 & 0 %
 & 28.32 %
 & 46.64 %
 & 18.46 %
\\
\midrule
SparDA$^\dagger$ & 1 layer & 128 %
 & 40.90 %
 & 26.84 %
 & 61.34 %
 & 2 %
 & 49.31 %
 & 0 %
 & 27.75 %
 & 46.43 %
 & 18.53 %
\\
SparDA$^\dagger$ & 2 layers & 128 %
 & 40.82 %
 & 26.72 %
 & 58.51 %
 & 0 %
 & 44.62 %
 & 0 %
 & 26.29 %
 & 46.09 %
 & 18.55 %
\\
\midrule
MFlashKV-Post & 2-M & \textbf{18} %
 & \underline{82.44} %
 & 33.03 %
 & 82.44 %
 & 46 %
 & 69.08 %
 & 6 %
 & 66.44 %
 & \textbf{47.11} %
 & \textbf{17.33} %
\\
\midrule
FA-KV M4 & 2-M & \textbf{18} %
 & 82.13 %
 & 44.93 %
 & \textbf{87.32} %
 & \underline{90} %
 & \underline{71.34} %
 & \textbf{14} %
 & \textbf{68.77} %
 & 46.95 %
 & 17.38 %
\\
FA-KV M2 & 2-M & 34 %
 & \textbf{82.80} %
 & \textbf{46.22} %
 & \underline{87.31} %
 & \textbf{92} %
 & \textbf{72.63} %
 & \underline{12} %
 & \underline{68.20} %
 & 47.03 %
 & 17.41 %
\\
\bottomrule\end{tabular}}
\end{table*}

%% file: sections/05_experiments.tex
\section{Experiments}
\label{sec:experiments}

We evaluate three design choices in FA-KV: preserving independent per-head rankings under a shared index budget, calibrating and distilling the early selector on a frozen GQA backbone, and issuing final SSD reads two layers ahead.

\subsection{Experimental setup}
\label{sec:protocol}

\paragraphhead{Quality and reasoning}
We evaluate frozen Qwen3-8B with YaRN \citep{yang2025qwen3,peng2024yarn}, running dense prefill and sparse decoding with BF16 KV on an RTX 6000 Ada. Our primary comparison pairs Post with FA-KV M4 under the 2-M schedule, 18 index bytes/token per offloaded layer, 128 nonlocal pages/KV head, and 50M distillation tokens; M2 shares across two layers (34 bytes). Full KV gives the dense reference, and the oracle ranks pages by target-layer dense attention mass (\cref{sec:sharing_cost}).

\begin{figure*}[t]
\centering
\includegraphics[width=\paperFigureWidth]{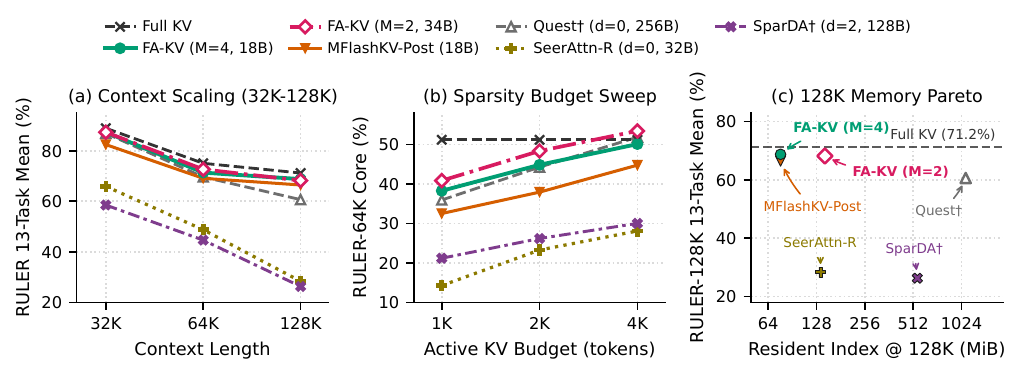}
\caption{\textbf{Context length, active KV and resident index size.} (a) Mean over 13 RULER tasks with 2K nonlocal tokens per KV head. (b) Varying the number of selected tokens on six tasks at 64K. (c) At 128K, Post and M4 occupy the same horizontal position: both keep a 76.5%
~MiB index per sequence.}
\label{fig:scaling}
\end{figure*}

Quest and the released SeerAttention-R checkpoint select at the target layer \citep{tang2024quest,gao2025seerattentiona}. A dagger marks adaptations to our per-head budget. We train SparDA$^\dagger$ with its original one-layer forecast \citep{fu2026sparda} and a two-layer variant, both using 32-token mean pooling at stride 16 and top-$k$ plus rest KL. Quest$^\dagger$ takes the maximum over each group's four query heads; taking the union instead inflates active pages by 1.83%
$\times$ at 32K.

\paragraphhead{Physical SSD serving}
We time steady-state decoding with FP8 KV on one RTX 6000D. Quality and serving use independently trained 50M instances of the same configurations. Fixed batches of PG-19 prompts \citep{rae2020compressive} use four physical prefix slots and separate request caches. Following \citet{xu2026mflashkv}, we adapt Janus \citep{he2026efficient} to decoding: undistilled M4 predicts two layers ahead and Quest$^\dagger$ selects at the target layer. We time steps 33--512 after prefill (\cref{app:nvme_details}).

\subsection{Why shared page ranking fails on frozen GQA}
\label{sec:exp_retrieval}

\paragraphhead{Head coverage on Qwen3-8B}
\Cref{tab:main_longctx} compares the two trained selectors at the same 18-byte budget and 2-M schedule. Post and FA-KV M4 capture nearly identical overall nonlocal attention mass on held-out text (82.44%
\% vs.\ 82.13%
\%), yet on RULER-32K MK3 \citep{hsieh2025ruler}, Post collapses to 46%
\% while M4 reaches 90%
\% (Full KV: 92%
\%, M2: 92%
\%). Across 50 paired prompts, M4 wins 24%
~cases vs.\ 2%
~reversals (+44%
~pp, 95\% CI $[28%
,60%
]$). Spike recall reveals a gap in per-head coverage: 33.03%
\% for Post versus 44.93%
\% for M4 (M2: 46.22%
\%). Across the eight non-oracle sparse selectors in \cref{tab:main_longctx}, Pearson's $r$ between spike recall and MK3 accuracy is 0.79%
~at 32K and 0.76%
~at 64K.

\paragraphhead{Task divergence and scaling to 128K}
Shared and per-head rankings agree on high-redundancy reading and language modeling, where multiple cues support the answer: Post and M4 score 47.11%
~and 46.95%
~on LongBench \citep{bai2024longbench}, with 128K PG-19 perplexities of 17.33%
~and 17.38%
. Divergence emerges on low-redundancy retrieval and frequency tracking: at 64K, MK3 rises from 6%
\% to 14%
\% (Full KV: 16%
\%); at 128K, common word extraction jumps from 8.67%
~to 22.67%
~and MK2 from 10%
\% to 16.67%
\%. Overall, M4 retains 98.2%
\%, 95.1%
\% and 96.6%
\% of Full KV across the 13 RULER tasks at 32K, 64K and 128K, beating Post by +4.89%
, +2.26%
~and +2.32%
~pp (\cref{fig:scaling}a).

\paragraphhead{Pareto efficiency and index-budget decoupling}
Despite selecting two layers early with a 76.5%
~MiB resident index at 128K (18 bytes), M4 outperforms target-layer Quest$^\dagger$ (256 bytes, 68.77%
~vs.\ 60.65%
, +8.12%
~pp), SeerAttention-R (32 bytes, 28.32%
), and two-layer SparDA$^\dagger$ (128 bytes, 26.29%
; \cref{fig:scaling}c). Holding the 18-byte M4 index fixed while scaling active tokens/head from 1K to 2K to 4K lifts the 64K six-task mean from 38.25%
~to 44.83%
~to 50.08%
~(\cref{fig:scaling}b).

\paragraphhead{Transfer to Llama-3.1-8B-Instruct}
We retrain both adapters on frozen Llama, which omits QK normalization. M4 raises MK3 accuracy over Post from 22%
\% to 96%
\% at 32K and from 0%
\% to 80%
\% at 64K (Full KV: 98%
\% and 94%
\%; \cref{tab:llama_transfer}).

\subsection{Head-specific selection and calibration}
\label{sec:controls}

\input{tables/controls}

\paragraphhead{Head-specific page choices}
On Qwen3-8B, we retrain Post and M4 with zero and random probe starts at 18 bytes and 50M tokens (\cref{tab:controls}a, \cref{tab:probes}). M4 wins all 14 task--initialization pairs by +15.81%
~pp on average, leaving mean nonlocal recall unchanged ($-0.18%
$~pp) while lifting spike recall by +11.69%
~pp. Among oracle-designated heads, we replace M4's page lists with Post's at the eight positions with the largest fractional recall loss under Post. Accuracy on 32K MK3 drops from 90%
\% to 74%
\%, whereas substituting a random head in each of those eight layers preserves 90.6%
\% (\cref{tab:controls}b; $J$-head sweeps in \cref{tab:swaps}).

\begin{figure*}[!t]
\centering
\includegraphics[width=\paperFigureWidth]{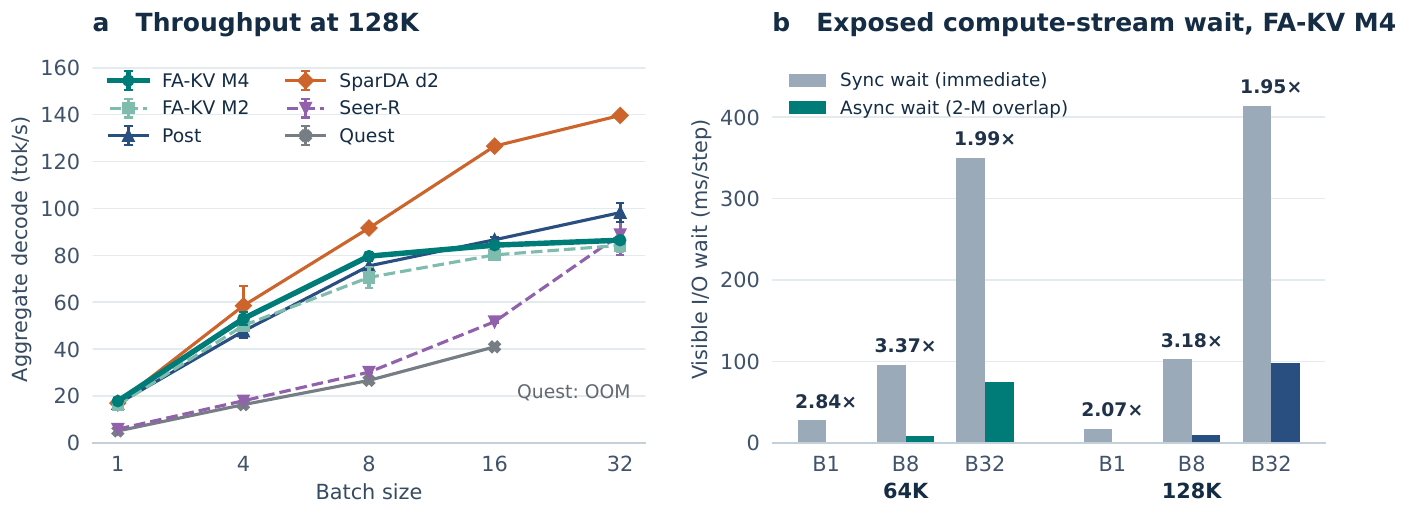}
\caption{\textbf{Decoding from physical NVMe.} (a) Aggregate throughput across batch sizes at 128K (sample SD error bars). (b) With FA-KV M4 page selections fixed, deferring wait from submission (Sync) to consumption (Async) hides most compute-stream I/O wait; labels give paired async/sync throughput ratios.}
\label{fig:nvme}
\end{figure*}

\paragraphhead{Calibration-guided post-training}
At 50M distillation tokens with the prior off, RRR/ridge initialization raises M4's 32K MK3 accuracy from 44%
\% (random) to 96%
\%. With 4.19%
M calibration tokens and just 5M distillation tokens, M4 scores 68%
\%. Our default prior penalizes drift from the calibrated projections, yielding 70%
\% at 5M and 90%
\% at 50M (\cref{tab:calibration,tab:subsets}).

\paragraphhead{Ablations}
Joint M4+M2 training peaks at 24.74%
~GiB. Calibration alone gives 41.93%
\% recall (\cref{tab:ablations}). On 64K Core, $m=2$ beats $m=1$ (45.50%
~vs.\ 41.50%
). Joint training with soft pooling lifts NL recall from 73.58%
\% to 82.57%
\%. At 32K, $\Delta_4$ is 6.25%
~pp for M4 versus 18.75%
~for frozen M2 and 25.00%
~for Post (\cref{fig:phase}).

\subsection{Online 32K long-CoT reasoning}
\label{sec:exp_reasoning}

\input{tables/reasoning_main}
\input{tables/tab3_nvme_serving}

Long chain-of-thought decoding continuously appends INT4 index keys every four generated tokens over tens of thousands of steps. We evaluate Qwen3-8B thinking mode ($\text{max\_new\_tokens}=32{,}768$) on MATH-500 \citep{hendrycks2021measuring,lightman2024let}, pooled AIME 2024--2025 (AIME-60), and GPQA-Diamond \citep{rein2024gpqa} with paired random streams (\cref{tab:reasoning_short}; full metrics in \cref{tab:main_reasoning,tab:aime_seeds}).

On MATH-500, FA-KV M4 reaches 88.2%
\% Pass@1 (441%
/500) and M2 reaches 88.0%
\%, tracking Full KV (89.0%
\%, McNemar $p=0.2188%
$) while edging Post (87.8%
\%), SeerAttention-R (87.8%
\%) and Quest$^\dagger$ (87.4%
\%) at a 0.60%
\% cap-hit rate. On AIME-60, M4 and M2 solve 43%
~and 45%
~of 60 problems (71.67%
\% and 75.00%
\%), vs.\ 42%
~for Full KV and 41%
~for Post. Moreover, 4-token sub-block indexing keeps AIME-60 32K cap hits at 11.67%
\% (M4), $-15.00$%
~pp vs.\ 64-token SeerAttention-R (26.67%
\%, $p=0.0039%
$). On GPQA-Diamond, M4 scores 58.08%
\% vs.\ 60.10%
\% for Full KV ($p=0.6177%
$; \cref{tab:app_paired_stats}).

\subsection{Physical NVMe SSD serving}
\label{sec:exp_nvme}

\paragraphhead{Target-layer sync, speculative correction, and committed 2-M reads}
At 128K and $B=8$, dense BF16 KV alone requires 144%
~GiB. With FP8 offloading and a 0.598%
~GiB prompt index, M4 peaks at 29.71%
~GiB on GPU and delivers 79.65%
~tokens/s (Post: 75.50%
; \cref{tab:nvme_serving,tab:tab_a7_vram_budget}). Residual overhead excludes the 38.94%
~ms no-I/O reference and indexing. (i) Quest$^\dagger$ reads 266.40%
~MiB/step with 214.20%
~ms of residual overhead (26.68%
~tokens/s), and SeerAttention-R incurs 155.67%
~ms at 113.20%
~MiB/step. (ii) Our Janus-style predictor covers 7.22%
\% of Quest$^\dagger$'s final pages. Prefetches and corrections total 1219.43%
~MiB/step, 4.58%
$\times$ the reads of Quest$^\dagger$ alone. The two passes spend 91.46%
~ms on indexing and cache management versus 20.90%
~ms for FA-KV M4 (\cref{tab:nvme_serving,tab:nvme_latency}). (iii) M4 commits final per-head pages at $\ell-2$, reading 272.12%
~MiB/step at 40.63%
~ms of residual overhead, close to Post (43.25%
~ms at 224.31%
~MiB/step; \cref{tab:nvme_serving}). Across 1280%
~steps, NVMe reads match FP8 replay bit-for-bit (\cref{tab:check}).

\questionhead{How much wait does early retrieval hide}
In separate paired M4 runs at 128K, deferring synchronization cuts compute-stream wait from 17.55%
~to 1.09%
~ms/step at $B=1$ (93.8%
\% hidden) and 102.73%
~to 9.83%
~ms/step at $B=8$ (90.4%
\% less wait). At $B=8$, throughput rises 3.18%
$\times$. At $B=32$, reads extend beyond the two-layer overlap window: M4 waits 98.55%
~ms/step but still achieves a 1.95%
$\times$ speedup. Async is faster in all 22%
~pairs (\cref{fig:nvme}b, \cref{tab:paired}).

\questionhead{How does performance scale with concurrency}
At 128K, M4 outpaces Post up to $B=8$, while Post leads at $B=16$ and $32$ (\cref{fig:nvme}a). At $B=32$ (\cref{tab:nvme_serving}), both activate the same number of pages, but M4's lower hit rate (71.61%
\% vs.\ 78.92%
\%) raises SSD traffic by 34.7%
\% (1235.71%
~vs.\ 917.49%
~MiB/step). M4 delivers 86.45%
~tokens/s, 12.0%
\% below Post's 98.22%
~tokens/s.

Post and M4 share an 18-byte index budget and peak at 64.65%
~and 64.64%
~GiB at $B=32$. In separate BF16 tests (\cref{tab:main_longctx}), they score 46%
\% and 90%
\% on RULER-32K MK3 and average 66.44%
~and 68.77%
~on RULER-128K, respectively. SparDA$^\dagger$ ($d=2$) is fastest at 139.67%
~tokens/s, peaks at 79.36%
~GiB and scores 26.29%
~on RULER-128K.

%% file: tables/controls.tex
\begin{table}[!htbp]
\paperTableStyle
\caption{\textbf{Head-specific selection on 32K MK3 (\%).} (a) Retrain with two probe initializations. (b) Replace page IDs at eight selected heads or at random heads in the same layers (mean of ten draws).}
\label{tab:controls}
\fitTable{%
\begin{tabular}{@{}lrrr@{}}\toprule
\multicolumn{4}{l}{\textit{(a) Retrain the selectors}}\\Probe init. & \multicolumn{2}{r}{Shared} & Per head\\\midrule
Zero & \multicolumn{2}{r}{40 %
} & 90 %
\\
Random & \multicolumn{2}{r}{48 %
} & 92 %
\\
\midrule\multicolumn{4}{l}{\textit{(b) Substitute pages at inference}}\\Recipient $\gets$ donor & Base & Target & Random\\\midrule
M4 $\gets$ Post & 90 %
 & 74 %
 & 90.6 %
\\
Post $\gets$ Oracle & 46 %
 & 48 %
 & 49.8 %
\\
\bottomrule\end{tabular}}
\end{table}

%% file: tables/reasoning_main.tex
\begin{table}[!htbp]
\paperTableStyle
\caption{\textbf{Online 32K thinking reasoning (Pass@1, \%).} All methods generate up to 32,768 tokens with online sparse cache updates. Bytes are per token per offloaded layer; Cap is the AIME-60 32K cap-hit rate (\%$\downarrow$). Full breakdowns appear in \cref{tab:main_reasoning}.}
\label{tab:reasoning_short}
\fitTable{%
\begin{tabular}{@{}lrrrrr@{}}\toprule
Method & Bytes & MATH-500 & AIME-60 & Cap$\downarrow$ & GPQA\\\midrule
Full KV & -- & 89.0 %
 & 70.0 %
 & 10.0 %
 & 60.1 %
\\
\midrule
Quest$^\dagger$ & 256 %
 & 87.4 %
 & 66.7 %
 & 15.0 %
 & 58.6 %
\\
SeerAttention-R & \underline{32} %
 & 87.8 %
 & 70.0 %
 & 26.7 %
 & \textbf{62.1} %
\\
\midrule
SparDA$^\dagger$ ($d{=}1$) & 128 %
 & \textbf{88.6} %
 & 70.0 %
 & 16.7 %
 & 60.6 %
\\
SparDA$^\dagger$ ($d{=}2$) & 128 %
 & \underline{88.2} %
 & \underline{73.3} %
 & 18.3 %
 & 60.6 %
\\
MFlashKV-Post & \textbf{18} %
 & 87.8 %
 & 68.3 %
 & \underline{13.3} %
 & \underline{61.1} %
\\
\midrule
FA-KV M4 & \textbf{18} %
 & \underline{88.2} %
 & 71.7 %
 & \textbf{11.7} %
 & 58.1 %
\\
FA-KV M2 & 34 %
 & 88.0 %
 & \textbf{75.0} %
 & \underline{13.3} %
 & 57.1 %
\\
\bottomrule\end{tabular}}
\end{table}

%% file: tables/tab3_nvme_serving.tex
\begin{table*}[t]
\paperTableStyle
\caption{\textbf{Physical NVMe decoding at 128K on one RTX 6000D.} Throughput, peak GPU memory, final-selection cache hit rate, SSD reads/step and residual overhead (step time minus the no-I/O reference [38.94%
~ms at $B=8$; 120.23%
~ms at $B=32$] and indexing/LRU overhead). Means over three trials (max for peak); Janus-style sums speculative and corrective reads.}
\label{tab:nvme_serving}
\fitTable{%
\begin{tabular}{@{}lrrrrrrrrrr@{}}\toprule
&\multicolumn{5}{c}{$B=8$}&\multicolumn{5}{c}{$B=32$}\\\cmidrule(lr){2-6}\cmidrule(lr){7-11}Method & tok/s & GiB & Hit (\%) & MiB/step & Resid. (ms) & tok/s & GiB & Hit (\%) & MiB/step & Resid. (ms)\\\midrule
Full KV (GPU) & OOM & -- & -- & -- & -- & OOM & -- & -- & -- & --\\
\midrule
Quest$^\dagger$ & 26.68 %
 & 37.645 %
 & 75.51 %
 & 266.40 %
 & 214.20 %
 & OOM & -- & -- & -- & --\\
SeerAttention-R & 30.18 %
 & 30.204 %
 & 89.60 %
 & 113.20 %
 & 155.67 %
 & 88.86 %
 & 66.627 %
 & 91.26 %
 & 380.21 %
 & 178.08 %
\\
Janus-style & 20.25 %
 & 38.249 %
 & 75.51 %
 & 1219.43 %
 & 266.22 %
 & OOM & -- & -- & -- & --\\
\midrule
SparDA$^\dagger$ ($d=1$) & 86.72 %
 & 33.387 %
 & 85.64 %
 & 156.21 %
 & 32.67 %
 & 115.36 %
 & 79.360 %
 & 82.47 %
 & 763.04 %
 & 125.08 %
\\
SparDA$^\dagger$ ($d=2$) & 91.64 %
 & 33.387 %
 & 84.72 %
 & 166.22 %
 & 27.54 %
 & 139.67 %
 & 79.360 %
 & 84.23 %
 & 686.42 %
 & 78.90 %
\\
\midrule
Post & 75.50 %
 & 29.708 %
 & 79.38 %
 & 224.31 %
 & 43.25 %
 & 98.22 %
 & 64.646 %
 & 78.92 %
 & 917.49 %
 & 179.09 %
\\
\midrule
FA-KV M4 & 79.65 %
 & 29.705 %
 & 74.99 %
 & 272.12 %
 & 40.63 %
 & 86.45 %
 & 64.635 %
 & 71.61 %
 & 1235.71 %
 & 203.69 %
\\
FA-KV M2 & 70.60 %
 & 30.240 %
 & 71.12 %
 & 314.24 %
 & 49.58 %
 & 84.25 %
 & 66.774 %
 & 70.65 %
 & 1277.35 %
 & 209.80 %
\\
\bottomrule\end{tabular}}
\end{table*}

%% file: sections/06_related_work.tex
\section{Related Work}
\label{sec:related}

\paragraphhead{Page selection across heads}
Eviction limits the resident KV set \citep{zhang2023h2o,xiao2024efficient}. Page-EntroKV weights query heads by entropy within each GQA group for eviction \citep{s2026page}. At the target layer, COBS estimates block attention mass per KV head from key means and covariances \citep{tian2026cobs}. Heads differ in what they retrieve \citep{xiao2025duoattention,zhang2026lost,yang2026autonomy}. PulseInfer's SoloHead chooses one retrieval head per layer offline and broadcasts its block choices to coalesce transfers from host memory \citep{zhang2026pulseinfer}. Post learns one ranking across KV heads. FA-KV lets each KV head choose its own pages.

\paragraphhead{Cross-layer sharing}
IndexCache reuses token IDs so later layers skip scoring \citep{bai2026indexcache}. LatentIndex shares continuous index keys, folds decoders into queries and optionally limits later scans to the anchor's candidates \citep{wang2026latentindex}. Its training-free variant fits native indexer keys. FA-KV fits frozen GQA attention keys and predicts queries two layers early. Sharing saves memory while each layer scans the full nonlocal index. TALA \citep{zheng2026breaking} compresses the KV cache across layers by sharing token features while reserving stage-specific capacity for context. FA-KV applies a similar principle to the index: adjacent layers share keys, while layer-specific queries select pages independently for each KV head.

\paragraphhead{Training and pooling}
Sparse selectors can train with the backbone \citep{yuan2025native,zhao2026infllm} or via distillation \citep{gao2025seerattention,dai2026position}. We distill per KV head. \Cref{fig:phase} tests how pooling affects sensitivity to position within a chunk \citep{zhu2026periodic}.

\paragraphhead{KV offloading and read timing}
ShadowKV retrieves values from host memory by block \citep{sun2025shadowkv}. YAKV selects individual tokens with quantized keys and improves on ShadowKV in multi-record extraction on Text2JSON \citep{bocharnikov2026cache}. InfiniGen and SparDA prefetch from DRAM \citep{lee2024infinigen,fu2026sparda}. KVSwap predicts disk blocks one layer ahead \citep{zhang2026kvswap}. DUAL-BLADE overlaps sequential NVMe transfers with GPU DMA \citep{jeong2026dual}. Janus predicts reads during append prefill and fetches missing blocks at the target layer \citep{he2026efficient}. MSA2 pools index keys over four tokens and selects one shared list two layers ahead \citep{lai2026minimax}. MFlashKV maps each missing MQA block to one 4\,KiB read \citep{xu2026mflashkv}. FA-KV keeps the read size and lookahead while committing a separate read set per KV head during decoding.

%% file: sections/07_conclusion.tex
\section{Conclusion}
\label{sec:conclusion}

A shared ranking forces KV heads to compete for page positions. FlashAdapter-KV decouples index storage from head-specific selection by sharing soft-pooled INT4 keys across adjacent layers. Closed-form RRR and ridge calibration followed by Mass-KL distillation let each head select pages two layers ahead. At about 18 bytes per token per offloaded layer, FA-KV improves multi-key retrieval over Post on frozen Qwen3-8B and Llama-3.1-8B-Instruct. On Qwen3-8B, it supports 32K long-CoT reasoning and overlaps final 4\,KiB per-head NVMe reads with computation without speculative reads.

%% file: sections/08_statements.tex
\section*{Impact Statement}
Reducing GPU memory requirements can make long-context models more accessible on a single accelerator. Moving the cache to persistent storage also extends the lifetime of potentially sensitive prompt representations. Deployments handling private documents should isolate requests and manage access to stored pages and their deletion when a session ends. For applications that depend on precise recall, task-level retrieval checks are particularly useful because aggregate attention coverage can conceal errors.

\section*{AI Disclosure Statement}
The authors used OpenAI Codex to help organize the literature and experimental records, write and inspect analysis code, prepare tables and figures, and draft and revise the manuscript. The authors take responsibility for the content of the paper.

%% file: sections/99_appendix.tex
\section{Calibration, RoPE Commutation, and Single-Layer-Graph Gradients}
\label{app:proofs}

The appendices cover calibration and key geometry (\cref{app:proofs}), head interventions and ablations (\cref{app:training}), task scores and sampling stability (\cref{app:full_longctx}), NVMe runtime and memory accounting (\cref{app:nvme_details}), and transfer to Llama-3.1-8B-Instruct (\cref{app:llama}).

\input{tables/geometry}

\paragraphhead{Frequency selection}
For each KV head and rotary plane, we multiply the summed variance of the two pre-rotation key coordinates by the mean squared query norm in that plane, averaged across the $G=4$ query heads of the KV group. Summing these products across the layers in group $\mathcal G_g$, we retain the 32 highest-scoring planes so that the 64-dimensional index latent concentrates capacity on rotary frequencies carrying both high query energy and high key variation. The index uses the same split-half coordinate pairing as Qwen3-8B.

\paragraphhead{Complex reduced-rank regression}
On a retained rotary plane and KV head, let $C_{xx}$ denote the regularized second moment of the centered anchor inputs and $C_{xk}$ their cross-moment with the stacked complex key targets across $\mathcal G_g$. If $v$ is the leading right singular vector of the whitened cross-moment $C_{xx}^{-1/2}C_{xk}$, define $p'=C_{xx}^{-1}C_{xk}v$ and $s=(p'{}^*C_{xx}p')^{1/2}$. The normalized encoder vector and row of layer-specific complex decoder coefficients are $p=p'/s$ and $c^\top=s v^*$, solving the rank-one reduced-rank regression problem while fixing the variance scale of the shared latent prior to INT4 quantization.

\paragraphhead{Folding the layer decoder into queries}
On a plane with rotary frequency $\theta$, represent $a+ib\in\mathbb C$ by the $2\times 2$ matrix $C(a+ib)=\left(\begin{smallmatrix}a&-b\\ b&a\end{smallmatrix}\right)$ and let $R(t)$ denote planar rotation through angle $t\theta$. Because both operators act as complex multiplication, $C$ and $C^\top$ commute with $R(t)$. Consequently, for a query at decode step $t$ and a shared latent key at historical position $i$,
\begin{equation}
 \langle R(t)q,R(i)Cz\rangle
 =\langle C^\top R(t)q,R(i)z\rangle
 =\langle R(t)C^\top q,R(i)z\rangle .
\end{equation}
Summing across the 32 retained planes transfers each layer's complex decoder $c_\ell$ onto its query side with zero runtime key reconstruction. Before folding $C^\top$ into Qwen3-8B's native query projections, we linearize each head's query RMSNorm around its calibration mean RMS $\bar r_{\ell,q}$ and learned gain $\gamma_{\ell}^{\rm Q}$, scaling raw query weights by $\gamma_{\ell}^{\rm Q}/\bar r_{\ell,q}$. Within each GQA group of $G=4$ folded query projections, we select the first projection and the projection with minimum flattened cosine similarity to it as cluster seeds, assign the remaining two projections to the nearer seed, and average within each cluster to form the $m=2$ target directions $U$ (defaulting to an equal pair split if a cluster is empty). In the weighted ridge fit of \cref{sec:training} over $n$ calibration queries, let $w_t$ be dense nonlocal attention mass summed across the four query heads of KV head $h$; we set $\omega_t=w_t/(\sum_{s=1}^n w_s + 10^{-2}n)$ and $\lambda = 10^{-2}\,\sigma_{\tilde x}^2$, where $\sigma_{\tilde x}^2$ is the mean squared entry of the early normalized inputs $\tilde x_{\ell,t}$.

\questionhead{Why share across layers rather than across heads}
We evaluate direct linear predictability between native pre-RoPE keys using rank-64 regression fitted on 16,384 calibration positions and tested on 8,192 held-out positions sampled every sixteenth token (\cref{tab:geometry}). Within the same layer, distinct KV heads predict one another with held-out $R^2=0.546%
$ and CKA $0.546%
$ (versus $R^2=0.922%
$ for the rank-64 identity reference). Across adjacent layers, held-out predictability is comparable whether head indices match ($R^2=0.521%
$) or permute ($R^2=0.526%
$, rising to $0.578%
$ under optimal one-to-one CKA matching), and degrades to $R^2=0.427%
$ eight layers apart. This distance dependence motivates short groups ($M\in\{2,4\}$). FA-KV projects each head's latent key from the full $d_{\rm model}$-dimensional anchor hidden state. Each layer scores the shared keys with its own $W_\ell$ and selects pages per head, avoiding competition for a single list (\cref{sec:sharing_cost}).

\paragraphhead{Exact gradient accumulation with single-layer graphs}
Let $K_g=F_g(P_g,v_g)$ denote the quantized shared key bank of group $g$ and $\mathcal D_\ell$ the contribution of layer $\ell\in\mathcal G_g$ to the Mass-KL term in \cref{eq:mass}, including its normalization factor. During the forward pass through $\mathcal G_g$, we detach $K_g$ as a leaf tensor at each layer $\ell$, backpropagate $\mathcal D_\ell$ immediately to accumulate the gradient of $W_\ell$ and release layer $\ell$'s activation graph, and accumulate $D_g=\sum_{\ell\in\mathcal G_g}\partial\mathcal D_\ell/\partial K_g$ in memory. At the end of group $g$, partitioning the sequence into 4,096-token chunks $c$ with encoder Jacobian $J_{P_g}F_{g,c}$ under the identical straight-through INT4 surrogate yields
\begin{equation}
 \nabla_{P_g}\mathcal L=
 \sum_c (J_{P_g}F_{g,c})^\top D_{g,c}
 +\frac{2\eta}{N_g\,|P_g|}(P_g-P_{g,0}),
\end{equation}
where $|P_g|$ counts scalar entries. The probe $v_g$ receives only the data gradient; the query prior adds $2\eta(W_\ell-W_{\ell,0})/(L_o|W_\ell|)$. We clip gradients and step the optimizer once per effective batch. By linearity of the vector--Jacobian product, this single-layer-graph schedule computes the exact same parameter gradients as holding all $M$ layer graphs simultaneously while bounding peak distillation memory to 24.74%
~GiB.

\section{Training Protocol, Causal Head Controls, and Component Ablations}
\label{app:training}

\begin{figure}[!htbp]
\centering
\includegraphics[width=\paperFigureWidth]{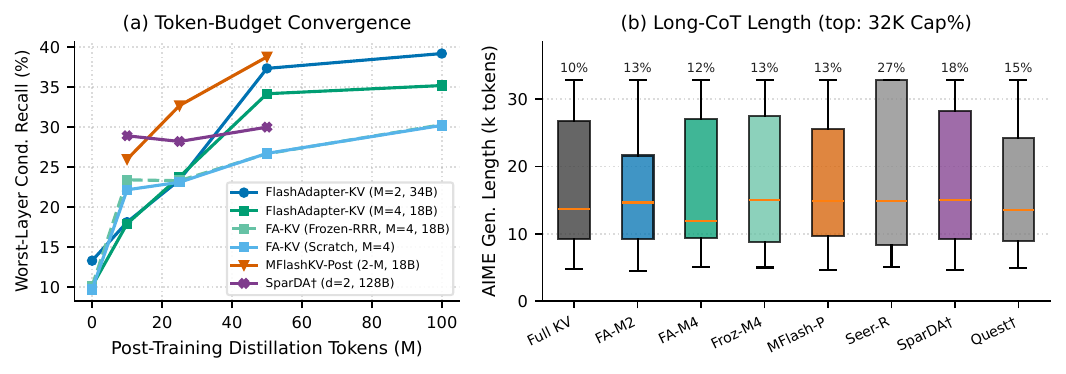}
\caption{\textbf{Distillation convergence and long-CoT generation length distributions.} Left: worst-layer conditional recall across distillation token budgets. Right: generated token lengths on AIME-60, annotated with the fraction of rollouts hitting the 32,768-token cap ($\mathrm{Cap}_{32\mathrm{K}}$); coarse 64-token gating increases budget exhaustion compared with 4-token sub-block indexing.}
\label{fig:budget}
\end{figure}

\begin{figure}[!htbp]
\centering
\includegraphics[width=\paperFigureWidth]{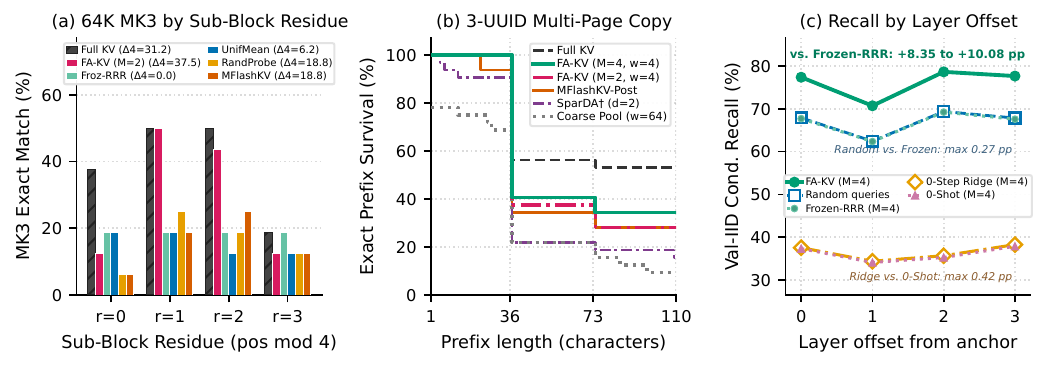}
\caption{\textbf{Rotary phase sensitivity, UUID copy survival, and intra-group offset recall.} Left: 64K MK3 accuracy stratified by needle start position modulo four. Center: percentage of 32 matched 64K prompts with an exact three-UUID prefix of length $j$. Right: on four held-out 32K sequences, FA-KV M4 improves conditional recall over Frozen-RRR by 8.35%
~to 10.08%
~pp across the four offsets.}
\label{fig:phase}
\end{figure}

\Cref{sec:controls} examines how retrieval responds to page substitutions at selected heads and how calibration interacts with distillation budget. Here we detail the training protocol, recall metrics, and three ablation suites:
\begin{enumerate}[leftmargin=*,itemsep=1pt,topsep=2pt]
\item \textbf{Probe and head-level controls} (\cref{tab:probes,tab:swaps}), comparing Post and M4 under matched probe initializations and replacing page lists at selected heads during decoding;
\item \textbf{Calibration initialization and token-budget trajectories} (\cref{fig:budget,tab:calibration,tab:subsets}), separating closed-form RRR/ridge initialization from the $\ell_2^2$ movement prior across 5M--50M tokens; and
\item \textbf{Optimization ladder, $(M,m)$ sharing grid, and sub-block pooling diagnostics} (\cref{tab:ablations,fig:phase}), testing each module from 0-shot calibration through joint anchor updates and $\bmod\,4$ rotary phase pooling.
\end{enumerate}

\paragraphhead{Distillation corpus, hyperparameters, and recall definitions}
We interleave FineWeb-Edu, OpenR1-Math-220k, and Evol-Instruct-Code in a 7:2:1 document cycle, partitioning documents deterministically by the first eight hexadecimal digits of their SHA-256 hash modulo 1,000: buckets 0--24 for development, 25--49 for held-out recall validation, 50--149 for closed-form calibration (512 sequences of 8,192 tokens), and 150--999 for distillation. Distillation packs 8,192-token sequences with position-skipped rotary offsets spanning up to 128K, using an effective batch of two sequences with 128 evenly spaced query positions over the final three quarters of each sequence. We optimize with AdamW (cosine decay from $15\times10^{-4}$ to $15\times10^{-5}$ over 50M tokens for query projections, half that learning rate for anchor projections and probes, zero weight decay). Post uses the same 50M-token data stream with its own gradient clipping. Post initializes projections randomly and seeds its 4-token probe with the mean initial index query over up to 1,024 tokens in the first batch; Post pools scores across 16 width-128 queries into a single ranking, whereas M4 scores eight pairs of width-64 queries independently.

\paragraphhead{Calibration and distillation cost}
The 5M--50M budgets count distillation tokens. On an RTX 6000 Ada, the separate 4.19%
M-token calibration pass, projection fitting and development-set checks took 1.53%
~hours. We reuse this initialization. Joint M4 and M2 distillation to 50M tokens took 3.36%
~hours, bringing the sum of job times to 4.89%
~hours.

For attention coverage on held-out text, let $W_{\ell th}=G\sum_{u\in\mathcal H_t}A_{\ell thu}$ be dense nonlocal attention mass for KV head $h$ at layer $\ell$ and step $t$, and $C_{\ell th}$ the mass on selected pages. Aggregate nonlocal recall (NL) is $\sum C_{\ell th}/\sum W_{\ell th}$. Conditional recall $R_{\ell,h}$ averages $C_{\ell th}/W_{\ell th}$ over nonlocal-active steps with $W_{\ell th}\ge 1/5$ (falling back to the aggregate ratio if empty). \emph{Spike recall} takes $\min_{\ell\in\{2,\dots,35\}} R_{\ell,h_\ell^*}$ over each layer's highest-oracle-recall head $h_\ell^*$, while \emph{worst-offset recall} ($\mathrm{Recall}_{\mathrm{WO}}$) averages conditional recall across heads and groups at each intra-group layer offset $\ell-a_g$ and takes the minimum across offsets.

\input{tables/probes}
\input{tables/swaps}

\paragraphhead{Suite 1: Probe-initialization controls and $J$-layer causal page swaps}
\Cref{tab:probes} compares Post and M4 under both zero and Gaussian ($\mathcal N(0, d_{\rm idx}^{-1})$) probe starts after 50M tokens at 18 bytes/token/layer. Relative to Post, M4 leaves aggregate NL recall virtually unchanged ($-0.18%
$~pp mean change), raises spike recall by +11.69%
~pp and improves every one of the 14 task--initialization pairs (+15.81%
~pp mean gain, including +47.00%
~pp on 32K MK3 and +16.33%
~pp on 128K CWE).

\Cref{tab:swaps} extends the inference-time page-ID substitution experiment across $J\in\{1,4,8,16,32\}$ layers ranked by decreasing fractional spike-head recall loss $1-R_{\ell,h_\ell^*}^{\rm Post}/R_{\ell,h_\ell^*}^{\rm oracle}$ (50 prompts at 32K/64K, 30 at 128K). Injecting Post's selected page IDs into FA-KV M4 solely at the single target spike head $h_\ell^*$ of the top $J=1$ and $J=8$ layers drops 32K MK3 from 90.00%
\% to 80.00%
\% and 74.00%
\%, whereas overwriting a random head in the exact same layers leaves accuracy at 92.00%
\% and 90.60%
\%. In Post, giving one head per selected layer its oracle pages leaves the other seven on the shared list. At $J=8$, six answers become correct and five become incorrect, moving accuracy from 46%
\% to 48%
\% (random heads: 49.8%
\%). Thus the targeted substitutions have a much larger effect in M4.

\input{tables/calibration}
\input{tables/subsets}

\paragraphhead{Suite 2: Calibration start, prior regularization, and token budget}
All four M4 variants in \cref{tab:calibration,tab:subsets} use the same zero-initialized pooling probe, rotary planes and centering means. We vary the initial projections $P_g,W_\ell$ (random or calibrated) and the penalty on their distance from the calibrated solutions ($\eta=0$ or $10^{-4}$). We evaluate 32K MK3 and six Core tasks at 64K and 128K (20 and 12 prompts per task, respectively). After 5M distillation tokens, calibrated starts reach 68%
\% to 70%
\% on 32K MK3, outperforming random projection starts with ten times as many distillation tokens (44%
\%). At 50M tokens, calibration lifts 64K Core from 39.42%
\% to 44.08%
\% (with prior) and 45.83%
\% (without prior), and lifts 128K Core from 33.89%
\% to 35.14%
\% and 38.19%
\%, respectively. With calibrated starts, the default prior improves both Core averages at 5M tokens (36.75%
\% vs.\ 34.08%
\% on 64K Core; 32.36%
\% vs.\ 30.83%
\% on 128K Core). At 50M, the unregularized variant scores higher on both Core subsets and on 32K MK3.

\input{tables/tab4_ablations}

\paragraphhead{Suite 3: Optimization ladder, $(M,m)$ sharing grid, and sub-block pooling}
\Cref{tab:ablations}a traces the M4/M2 mechanism ladder on the six-task Core split (MK2, MK3, S3, VT, CWE, QA2). Zero-shot decoder-folded projections and 0-step ridge calibration provide an immediate starting geometry (41.71%
\% and 41.93%
\% NL recall; 42.50%
\% and 42.17%
\% 64K Core), but require Mass-KL distillation to align two-layer lookahead queries with sparse page rankings (73.58%
\% recall under frozen RRR). Within the GQA group ($G=4$), $m=2$ subqueries per KV head outperform $m=1$ at zero extra key memory (45.50%
\% vs.\ 41.50%
\% on 64K Core; 35.56%
\% vs.\ 32.78%
\% on 128K Core). Moving from a frozen anchor with energy pooling to joint anchor training with signed soft pooling lifts M4 NL recall from 73.58%
\% to 82.57%
\% (82.13%
\% on the B1 evaluation split, exceeding unshared frozen $M=1$ at 77.74%
\% while using 18.0%
~vs.\ 68.0%
~bytes/token/layer) and raises worst-offset recall $\mathrm{Recall}_{\mathrm{WO}}$ from 62.34%
\% to 70.69%
\% (75.46%
\% for M2).

Compared with the frozen anchor, jointly trained M4 improves the RULER average at 32K and 128K but scores lower on 64K RULER (particularly CWE) and GPQA-Diamond (\cref{tab:app_ruler_32k,tab:app_ruler_64k,tab:app_ruler_128k,tab:main_reasoning}).

In \cref{tab:ablations}b and \cref{fig:phase}, coarse 64-token mean pooling collapses rotary phase structure (26.66%
\% NL recall, 0.00%
\% on 64K Mod4). At width $w=4$, unsigned $\ell_2^2$ energy pooling and 1-head random-probe Post leave large 32K $\bmod\,4$ phase gaps ($\Delta_4=18.75%
$~pp and 25.00%
~pp), whereas zero-initialized signed soft-probe pooling starts from uniform phase-neutral weights and reduces $\Delta_4$ to 6.25%
~pp while lifting 64K Mod4 accuracy to 25.00%
\% (M4) and 29.69%
\% (M2).

\section{Full Long-Context Breakdowns, Reasoning Metrics, and Sampling Stability}
\label{app:full_longctx}

\paragraphhead{Paired statistical methodology}
Every method is evaluated on identical prompt sets and paired per-problem random streams. For 13-task RULER macro-averages, we perform 10,000 paired bootstrap resamples stratified within each task before equal-weight task averaging; for single tasks and reasoning benchmarks, we resample problems directly from prompt-level score differences prior to display rounding (\cref{tab:app_paired_stats}). Binary per-problem contrasts additionally report discordant counts $(c_{10}, c_{01})$ and exact two-sided McNemar $p$-values.

\input{tables/tab_a8_paired_stats}
\input{tables/tab2_reasoning}
\input{tables/aime_seeds}

\paragraphhead{Online 32K thinking reasoning and three-seed AIME-60 sampling stability}
All reasoning runs use Qwen3-8B thinking mode with nucleus sampling, top-$20$ token filtering, and a 32,768-token generation cap; \cref{tab:main_reasoning} reports the full nine-method comparison. Under the primary seed-0 paired stream across all nine methods, FA-KV M4 solves 441%
/500 problems on MATH-500 (88.20%
\%) and M2 solves 440%
/500 (88.00%
\%), matching Full KV within statistical noise (445%
/500, 89.00%
\%, paired 95\% CI $[-1.80%
,+0.00%
]$~pp, McNemar $p=0.2188%
$) and edging Post (439%
/500, 87.80%
\%, paired CI $[-0.60%
,+1.60%
]$~pp). On GPQA-Diamond (198 problems), M4 solves 115%
~problems (58.08%
\%) versus 119%
~for Full KV (60.10%
\%, paired CI $[-7.58%
,+4.04%
]$~pp, $p=0.6177%
$). On seed-0 AIME-60 (30 problems each from AIME 2024 and AIME 2025), M4 and M2 solve 43%
~and 45%
~of 60 problems (71.67%
\% and 75.00%
\%).

Because 60-problem contest benchmarks carry non-trivial single-seed sampling variance under stochastic long-CoT decoding, \cref{tab:aime_seeds} evaluates two additional paired sampling seeds (seeds $1$ and $2$, yielding $60\times 3=180$ rollouts per method and 900 rollouts total) on the exact same frozen 50M Ada checkpoint, scorer, and sampling configuration. Note that this protocol measures generation sampling stability for fixed adapter weights rather than multi-run distillation variance. Across 180 rollouts per method (problem-clustered bootstrap stratified by contest year), FA-KV M4 averages 70.00%
\% ($\mathrm{SD}=2.89%
$~pp, 126%
/180 solved), tracking Full KV (71.67%
\%, $\mathrm{SD}=2.89%
$~pp, paired CI $[-6.11%
,+2.78%
]$~pp) and Post (70.56%
\%, paired CI $[-6.11%
,+5.00%
]$~pp). FA-KV M2 reaches 76.67%
\% ($\mathrm{SD}=1.67%
$~pp, 138%
/180 solved), outperforming both Full KV (paired CI $[+1.11%
,+9.44%
]$~pp) and Post ($[+1.11%
,+11.12%
]$~pp). Both M4 and M2 keep three-seed 32K cap-hit rates low (12.78%
\% and 11.11%
\%) relative to 64-token SeerAttention-R (25.00%
\%, paired cap-hit reduction 95\% CI $[-20.00%
,-5.00%
]$~pp for M4).

\input{tables/tab_a1_ruler_32k}
\input{tables/tab_a2_ruler_64k}
\input{tables/tab_a3_ruler_128k}

\paragraphhead{Per-task RULER, LongBench, and PG-19 breakdowns}
\Cref{tab:app_ruler_32k,tab:app_ruler_64k,tab:app_ruler_128k} report all 13 RULER tasks at 32K (50 prompts/task), 64K (50 prompts/task), and 128K (30 prompts/task): single-key NIAH (S1--S3), multi-key NIAH (MK1--MK3), multi-value (MV), multi-query (MQ), variable tracking (VT), common/frequent word extraction (CWE/FWE), and multi-document QA (QA1--QA2). The target-layer oracle selects top-$k=128$ pages under the current step's dense attention distribution; because sparse page choices alter subsequent hidden states during multi-token generation, task accuracy can occasionally exceed or trail Full KV slightly. \Cref{tab:app_longbench_pg19} gives the 16-dataset LongBench breakdown (1,600 examples total, equal-weight macro-average) alongside PG-19 sliding-tail perplexity from 32K to 128K.

\input{tables/tab_a4_longbench_pg19}

\section{Physical NVMe Runtime, Latency Decomposition, and System Sensitivity}
\label{app:nvme_details}

\paragraphhead{Checkpoint provenance and storage consistency}
Quality evaluations (\cref{tab:main_longctx,tab:reasoning_short,tab:main_reasoning}) run BF16 sparse decoding on an RTX 6000 Ada, whereas physical NVMe serving experiments (\cref{tab:nvme_serving,tab:nvme_latency,tab:matrix}) run FP8 offloaded KV decoding on an RTX 6000D using an independently trained 50M-token checkpoint of the identical configurations; we report each suite on its respective platform without pooling them as multi-seed training runs or claiming a single binary produced both tables. To verify the physical storage stack at the serving precision, \cref{tab:check} compares teacher-forced FP8 NVMe decoding against an in-memory FP8 reference across 20 prompt--configuration combinations (1280%
~steps total across 32K/128K and M4/M2), recording zero page-ID mismatches, zero maximum absolute attention or logit error, and exact top-1 token agreement.

\begin{algorithm}[!htbp]
\caption{One FA-KV decode step at position $t$}
\label{alg:serve}
\begin{algorithmic}[1]
\FOR{layer $j=0,\ldots,35$}
  \IF{$j$ is an anchor $a_g$}
    \STATE Buffer normalized input $x_{a_g,t}$; every 4 steps append pooled INT4 key by \cref{eq:pool}
  \ENDIF
  \STATE Compute native Q, K, V
  \IF{$j\ge 2$}
    \STATE Complete pending reads and H2D copies for $j$; scatter fetched blocks into reserved LRU slots
    \STATE Update the local window; gather active pages in BF16 and concatenate with sink and local KV
  \ELSE
    \STATE Append K, V to the dense GPU cache
  \ENDIF
  \STATE Run attention and form post-attention residual $r_{j,t}$
  \IF{$j+2<36$}
    \STATE Set $\ell=j+2$ and form $\tilde x_{\ell,t}=\operatorname{RMSNorm}_\ell(r_{j,t})$ by \cref{eq:early}
    \STATE Run fused Triton INT4 scoring and select top-$k$ nonlocal pages per head by \cref{eq:score}
    \STATE Query C++ LRU manager, reserve miss slots and submit async \texttt{O\_DIRECT} reads to staging buffer $(\ell\bmod 4)$
  \ENDIF
  \STATE Run FFN of layer $j$
  \STATE \textbf{if} $2\le j+1<36$ \textbf{then} poll staging buffer $((j+1)\bmod 4)$ and launch async H2D copy if ready
\ENDFOR
\STATE In runs longer than the local window, queue completed 16-token KV pages from offloaded layers for SSD writes
\end{algorithmic}
\end{algorithm}

\paragraphhead{Dual-stream execution and timing protocol}
The 128K sweep uses four Samsung NVMe SSDs (\texttt{MZQL23T8HCLS-00A07}) in Linux RAID~5. Application bandwidth is requested bytes divided by decode time. \Cref{alg:serve} uses separate compute and H2D streams, Linux KAIO with \texttt{O\_DIRECT}, four pinned buffers ($\ell\bmod 4$) and a GIL-free C++ LRU.

Request $b$ uses physical prefix slot $b\bmod 4$. The four slots hold four distinct PG-19 prefixes at 32K, two prefixes replicated twice at 64K and four copies of one prefix at 128K. Each request has a distinct 512-token prompt tail and its own page tables and LRU caches (256 pages per layer and KV head). Before timing, we run dense prefill, write prompt KV to SSD and warm the caches from the final 512 prompt positions. The same $B$ requests then decode greedily for 512 steps. All generated KV fits in the local window, so the timed SSD traffic consists of reads. We discard the first 32 steps and average trial throughput $480B/\sum_{i=33}^{512} t_i$ over three trials (five pairs at $B=1$ in \cref{tab:paired}; 128K async max/min: 1.193%
$\times$).

\input{tables/nvme_latency}
\input{tables/paired}

\paragraphhead{Residual overhead in the throughput sweep}
The no-I/O reference in \cref{tab:nvme_serving,tab:nvme_latency} runs attention with KV from fixed GPU slots. The residual includes ID transfers, read submission, waits and cache installation. At 128K, $B=8$, M4's residual is $100.47%
- 38.94%
- 20.90%
=40.63%
$~ms/step.

\paragraphhead{What a two-pass selector must do at the target layer}
Following the fetch-schedule analysis of \citet{xu2026mflashkv}, we distinguish target-layer selection from corrective reads. At 128K and $B=8$, our undistilled M4 predictor and Quest$^\dagger$ each select 128 pages per KV head. Their lists overlap on 7.22%
\% of the final pages. Of the pages Quest$^\dagger$ needs that are absent from the GPU cache, 95.00%
\% require synchronous correction on average. Among prefetched pages, we cache only those selected by Quest$^\dagger$. Better predictions can reduce corrective traffic, but the target layer still runs Quest$^\dagger$ to determine which pages attention uses.

Using the same no-I/O reference as \cref{tab:nvme_latency}, matching FA-KV M4's step time leaves $100.47%
- 38.94%
=61.53%
$~ms for both selection passes, cache management and all residual overhead. Our two-pass implementation spends 91.46%
~ms on indexing and cache management alone. Even with zero residual overhead, matching M4 would require reducing this time by 32.72%
\%. FA-KV instead uses its early page list directly.

\paragraphhead{Direct wait measurements in paired runs}
For \cref{tab:paired}, we verify identical page IDs, read offsets and output tokens in untimed runs and alternate trial order across pairs. Sync blocks the host after submission until the read and H2D copy finish. Async issues more computation and waits at the target layer. We sum CUDA event intervals around each wait on the compute stream. Step time spans embedding through token selection and device synchronization.

At 128K, $B=8$, mean step time falls from 317.87%
~to 99.85%
~ms, a reduction of 218.02%
~ms. Compute-stream wait falls by 92.90%
~ms (102.73%
~to 9.83%
~ms) and indexing time, including LRU, by 36.26%
~ms (56.94%
~to 20.68%
~ms). The remaining 88.86%
~ms reflects the net change in the rest of the step.

\input{tables/tab_a7_vram_budget}
\input{tables/check}

\paragraphhead{GPU memory accounting: why M4 and M2 have close total peaks}
\Cref{tab:tab_a7_vram_budget} reconciles analytical KV/index storage with measured peak GPU memory at 128K. Doubling the group size from $M=2$ to $M=4$ cuts the resident INT4 prompt index nearly in half---from 1.129%
~to 0.598%
~GiB at $B=8$ and from 4.516%
~to 2.391%
~GiB at $B=32$, matching the measured peak-memory differences of 0.535%
~GiB ($B=8$) and 2.139%
~GiB ($B=32$). The M4 and M2 indexes use $18/2048$ and $34/2048$ of the BF16 key bytes per offloaded layer, respectively. Three other terms dominate total peak VRAM: (i) the two un-offloaded dense layers (8.031%
~GiB at $B=8$; 32.125%
~GiB at $B=32$), (ii) the FP8 GPU hot cache and BF16 sink/local windows (2.673 GiB at $B=8$; 10.691 GiB at $B=32$), and (iii) frozen Qwen3-8B weights, adapters, and active-page gather workspaces (18.403%
~GiB at $B=8$; 19.428%
~GiB at $B=32$).

\paragraphhead{Host and SSD storage at 128K}
The four pinned read buffers reserve 512%
~MiB of host memory in total, sized for the largest batch ($B=32$). Storing each request's FP8 prompt KV separately for the 34 offloaded layers would require 68%
~GiB at $B=8$ or 272%
~GiB at $B=32$, whether in host DRAM or on SSD. The benchmark instead allocates one 35.99%
~GiB file for the sweep: four prefix copies plus 32 separate tails and space for 512 generated tokens per request.

\paragraphhead{Cache retention and SSD endurance}
Deleting a cache entry can leave data on persistent media. Deployments should enforce storage-level retention policies, reclaim abandoned pages after failures, and account for SSD endurance under sustained writes.

\input{tables/matrix}
\input{tables/tab_a5_nvme_sensitivity}

\paragraphhead{Full throughput matrix and system sensitivity sweeps}
Of the 165 planned configurations, 139 completed all three trials and 11 ran out of GPU memory (OOM). \Cref{tab:matrix} reports these outcomes and excludes the 15 short diagnostic runs with dense SSD offloading. We measured the 32K sparse configurations with $B\ge 16$ in a second matched session. \Cref{tab:tab_a5_nvme_sensitivity} isolates cache warm-up and per-head LRU quota at 64K, $B=4$: warming from the final 512 prefill top-$k$ lists lifts step-1 hit rate from 0.00%
\% (cold) and 31.18%
\% (contiguous tail) to 79.31%
\%, while doubling per-head quota from 256 to 512 pages raises steady hit rate from 74.26%
\% to 88.27%
\% and cuts SSD traffic from 140.02%
~to 63.79%
~MiB/step (\cref{tab:tab_a5_nvme_sensitivity}).

\clearpage
\input{tables/delay}
\input{tables/tab_a6_overhead_forensic}

\Cref{tab:delay} injects 0--150~$\mu$s of synthetic per-read delay at 64K, $B=8$, showing graceful step-time scaling under both 4\,KiB FP8 and 8\,KiB BF16 pages across two hardware sessions.

\Cref{tab:tab_a6_overhead_forensic} compares GPU-resident decoding paths on RTX 6000 Ada. We instantiate the FA-KV M4 runtime using frozen-anchor projections and a newly initialized soft probe. At $B=24$, this configuration achieves 387.98%
~tokens/s with 32.67%
~GiB peak GPU memory.

\section{Transfer to Llama-3.1-8B-Instruct}
\label{app:llama}

We freeze Llama-3.1-8B-Instruct \citep{grattafiori2024llama} and use its native rotary scaling. The model has eight KV heads, each serving four query heads, but omits QK normalization. We therefore calibrate M4 on the native pre-RoPE keys and use unit scaling for the query projection. We distill Post and M4 separately for 50M tokens each. Both select 128 nonlocal pages per KV head two layers ahead. With the first two layers dense, M4 shares eight banks across 30 offloaded layers, averaging 18.13%
~bytes per token per offloaded layer, versus 18%
~for Post.

\input{tables/llama_transfer}

\paragraphhead{Paired retrieval results}
Of the 50 MK3 prompts at 32K, M4 answers 38%
~correctly that Post misses, while Post answers 1%
~correctly that M4 misses. At 64K the corresponding counts are 40%
~and 0%
. At 128K, M4 improves MK2 from 6.67%
\% to 30%
\%, while Full KV reaches 83.33%
\% (\cref{tab:llama_transfer}).

\paragraphhead{Head coverage}
We measure recall on six held-out 32K sequences with 64 query positions per sequence. Spike recall takes the minimum over the 30 offloaded layers. Post and M4 have similar minima (41.41%
\% and 41.44%
\%), but at different positions: layer 23, head 7 for Post and layer 3, head 2 for M4 (zero-based). The minimum summarizes coverage at one head--layer pair, whereas each method makes page choices throughout the model.

%% file: tables/geometry.tex
\begin{table}[!htbp]
\paperTableStyle
\caption{\textbf{Cross-head and cross-layer linear predictability of native pre-RoPE keys.} Ordered head pairs, held-out rank-64 regression $R^2$, and linear centered kernel alignment (CKA) on Qwen3-8B.}
\label{tab:geometry}
\begin{tabular}{@{}lrrr@{}}\toprule
Pairing & Pairs & $R^2$ & CKA\\\midrule
Identity & 264 %
 & 0.922 %
 & 1.000 %
\\
Within layer, different head & 1848 %
 & 0.546 %
 & 0.546 %
\\
Adjacent, same head index & 264 %
 & 0.521 %
 & 0.523 %
\\
Adjacent, different index & 1848 %
 & 0.526 %
 & 0.528 %
\\
Adjacent, CKA matching & 264 %
 & 0.578 %
 & 0.618 %
\\
Eight layers apart, same index & 208 %
 & 0.427 %
 & 0.430 %
\\
\bottomrule\end{tabular}
\end{table}

%% file: tables/probes.tex
\begin{table}[!htbp]
\paperTableStyle[5pt]
\caption{\textbf{Controlled probe-initialization matrix after 50M tokens (\%).} Phase averages the four $\bmod\,4$ residue classes; Copy measures exact match on three UUIDs. Across all 14 task--initialization pairs, per-head selection improves task accuracy by +15.81%
~pp on average.}
\label{tab:probes}
\fitTable{%
\begin{tabular}{@{}lrrrrrrrrr@{}}\toprule
&\multicolumn{2}{c}{Recall}&\multicolumn{2}{c}{32K}&\multicolumn{3}{c}{64K}&\multicolumn{2}{c}{128K}\\\cmidrule(lr){2-3}\cmidrule(lr){4-5}\cmidrule(lr){6-8}\cmidrule(lr){9-10}Architecture, probe & NL & Spike & MK3 & Phase & MK3 & Phase & Copy & MK2 & CWE\\\midrule
Shared, zero & 82.77 %
 & 33.29 %
 & 40.00 %
 & 79.69 %
 & 2.00 %
 & 18.75 %
 & 34.00 %
 & 10.00 %
 & 8.67 %
\\
Shared, random & 82.82 %
 & 34.06 %
 & 48.00 %
 & 79.69 %
 & 4.00 %
 & 18.75 %
 & 34.00 %
 & 13.33 %
 & 5.33 %
\\
Per head, zero & 82.61 %
 & 45.16 %
 & 90.00 %
 & 95.31 %
 & 12.00 %
 & 28.12 %
 & 38.00 %
 & 13.33 %
 & 17.67 %
\\
Per head, random & 82.61 %
 & 45.57 %
 & 92.00 %
 & 98.44 %
 & 12.00 %
 & 29.69 %
 & 42.00 %
 & 20.00 %
 & 29.00 %
\\
\midrule
Mean $\Delta$ (Per head $-$ Shared) & $-0.18$ %
 & $+11.69$ %
 & $+47.00$ %
 & $+17.19$ %
 & $+9.00$ %
 & $+10.16$ %
 & $+6.00$ %
 & $+5.00$ %
 & $+16.33$ %
\\
\bottomrule\end{tabular}}
\end{table}

%% file: tables/swaps.tex
\begin{table}[!htbp]
\paperTableStyle
\caption{\textbf{Causal page-ID substitution across the top-$J$ spike-starved layers (\%).} \emph{Base} is the score without swaps in the same run. We swap one head per layer per step. Low targets the lowest oracle recall; Random averages ten draws at $J=8$ and uses one otherwise.}
\label{tab:swaps}
\fitTable{%
\begin{tabular}{@{}lrrrrrrrrr@{}}\toprule
&&\multicolumn{3}{c}{FA-KV receiving Post}&\multicolumn{4}{c}{Post receiving Oracle}&\\\cmidrule(lr){3-5}\cmidrule(lr){6-9}Task & $J$ & Base & Target & Random & Base & Target & Random & Low & Oracle\\\midrule
32K MK3 & 1 & 90.00 %
 & 80.00 %
 & 92.00 %
 & 46.00 %
 & 48.00 %
 & 50.00 %
 & 44.00 %
 & 96.00 %
\\
 & 4 & 90.00 %
 & 82.00 %
 & 92.00 %
 & 46.00 %
 & 50.00 %
 & 52.00 %
 & 44.00 %
 & 96.00 %
\\
 & 8 & 90.00 %
 & 74.00 %
 & 90.60 %
 & 46.00 %
 & 48.00 %
 & 49.80 %
 & 46.00 %
 & 96.00 %
\\
 & 16 & 90.00 %
 & 72.00 %
 & 88.00 %
 & 46.00 %
 & 50.00 %
 & 50.00 %
 & 50.00 %
 & 96.00 %
\\
 & 32 & 90.00 %
 & 72.00 %
 & 96.00 %
 & 46.00 %
 & 48.00 %
 & 52.00 %
 & 48.00 %
 & 96.00 %
\\
\midrule
64K MK3 & 1 & 14.00 %
 & 14.00 %
 & 16.00 %
 & 6.00 %
 & 6.00 %
 & 2.00 %
 & 2.00 %
 & 18.00 %
\\
 & 4 & 14.00 %
 & 14.00 %
 & 16.00 %
 & 6.00 %
 & 2.00 %
 & 4.00 %
 & 4.00 %
 & 18.00 %
\\
 & 8 & 14.00 %
 & 10.00 %
 & 17.00 %
 & 6.00 %
 & 4.00 %
 & 4.20 %
 & 6.00 %
 & 18.00 %
\\
 & 16 & 14.00 %
 & 10.00 %
 & 16.00 %
 & 6.00 %
 & 2.00 %
 & 4.00 %
 & 4.00 %
 & 18.00 %
\\
 & 32 & 14.00 %
 & 10.00 %
 & 16.00 %
 & 6.00 %
 & 2.00 %
 & 2.00 %
 & 4.00 %
 & 18.00 %
\\
\midrule
128K MK2 & 1 & 20.00 %
 & 16.67 %
 & 16.67 %
 & 10.00 %
 & 6.67 %
 & 10.00 %
 & 13.33 %
 & 43.33 %
\\
 & 4 & 20.00 %
 & 16.67 %
 & 16.67 %
 & 10.00 %
 & 6.67 %
 & 10.00 %
 & 10.00 %
 & 43.33 %
\\
 & 8 & 20.00 %
 & 16.67 %
 & 18.67 %
 & 10.00 %
 & 10.00 %
 & 8.00 %
 & 10.00 %
 & 43.33 %
\\
 & 16 & 20.00 %
 & 20.00 %
 & 16.67 %
 & 10.00 %
 & 10.00 %
 & 10.00 %
 & 10.00 %
 & 43.33 %
\\
 & 32 & 20.00 %
 & 13.33 %
 & 20.00 %
 & 10.00 %
 & 10.00 %
 & 16.67 %
 & 13.33 %
 & 43.33 %
\\
\bottomrule\end{tabular}}
\end{table}

%% file: tables/calibration.tex
\begin{table}[!htbp]
\paperTableStyle
\caption{\textbf{Calibration and training budget on 32K MK3 (\%).} Scores across distillation checkpoints; the prior penalizes movement from the calibrated projections.}
\label{tab:calibration}
\fitTable{%
\begin{tabular}{@{}llrrrr@{}}\toprule
Start & Prior & 5M & 10M & 25M & 50M\\\midrule
Random & Off & 4 %
 & 8 %
 & 18 %
 & 44 %
\\
Random & On & 6 %
 & 6 %
 & 22 %
 & 32 %
\\
Calibrated & Off & 68 %
 & 80 %
 & 88 %
 & 96 %
\\
Calibrated & On & 70 %
 & 66 %
 & 84 %
 & 90 %
\\
\bottomrule\end{tabular}}
\end{table}

%% file: tables/subsets.tex
\begin{table}[!htbp]
\paperTableStyle
\caption{\textbf{Calibration and training budget on 64K and 128K Core tasks (\%).} Average score over six retrieval and question answering tasks across distillation checkpoints.}
\label{tab:subsets}
\fitTable{%
\begin{tabular}{@{}llrrrrrrrr@{}}\toprule
& &\multicolumn{4}{c}{64K}&\multicolumn{4}{c}{128K}\\\cmidrule(lr){3-6}\cmidrule(lr){7-10}Start & Prior & 5M & 10M & 25M & 50M & 5M & 10M & 25M & 50M\\\midrule
Random & Off & 26.17 %
 & 32.83 %
 & 36.00 %
 & 39.42 %
 & 25.28 %
 & 27.92 %
 & 32.08 %
 & 33.89 %
\\
Random & On & 25.08 %
 & 24.42 %
 & 35.00 %
 & 39.92 %
 & 30.56 %
 & 24.44 %
 & 30.97 %
 & 34.58 %
\\
Calibrated & Off & 34.08 %
 & 32.58 %
 & 41.17 %
 & 45.83 %
 & 30.83 %
 & 29.86 %
 & 34.58 %
 & 38.19 %
\\
Calibrated & On & 36.75 %
 & 32.08 %
 & 39.67 %
 & 44.08 %
 & 32.36 %
 & 32.08 %
 & 31.53 %
 & 35.14 %
\\
\bottomrule\end{tabular}}
\end{table}

%% file: tables/tab4_ablations.tex
\begin{table}[!htbp]
\paperTableStyle
\caption{\textbf{Ablations on frozen Qwen3-8B} (ablation validation split). \textbf{(a)} \emph{Random Queries} freezes $P_g$ and trains $W_\ell$ from scratch with Mass-KL and $\ell_2^2$ pooling. \emph{Random} in \cref{tab:calibration,tab:subsets} trains both from scratch with signed soft-probe pooling. \textbf{(b)} 32K $\bmod\,4$ gap ($\Delta_4$), 64K $\bmod\,4$ accuracy and 3-UUID copy survival (SCL), and 128K cache hit rate ($B=8$, 512 simulated steps).}
\label{tab:ablations}
\begin{subtable}[t]{\linewidth}
\paperTableStyle
\caption{Optimization ladder \& $(M, m)$ grid.}
\label{tab:abl_ladder}
\fitTable{%
\begin{tabular}{lccccc}
\toprule
\textbf{Variant} & \textbf{B/tok} & $\mathrm{Recall}_{\mathrm{NL}}$ & $\mathrm{Recall}_{\mathrm{WO}}$ & \textbf{64K Core} & \textbf{128K Core} \\
\midrule
  0-Shot Absorbed ($M{=}4, m{=}2$)
     & 18.0 %
     & 41.71 %
     & 34.10 %
     & 42.50 %
     & 32.50 %
    \\
  0-Step Closed-Form Ridge ($M{=}4, m{=}2$)
     & 18.0 %
     & 41.93 %
     & 34.38 %
     & 42.17 %
     & 30.55 %
    \\
\midrule
  Frozen RRR + Random Queries ($M{=}4, m{=}2$)
     & 18.0 %
     & 73.73 %
     & 62.43 %
     & 45.92 %
     & \underline{37.50} %
    \\
  Frozen-RRR + $\ell_2^2$ ($M{=}4, m{=}1$)
     & 18.0 %
     & 72.42 %
     & 61.16 %
     & 41.50 %
     & 32.78 %
    \\
  Frozen-RRR + $\ell_2^2$ ($M{=}4, m{=}2$)
     & 18.0 %
     & 73.58 %
     & 62.34 %
     & 45.50 %
     & 35.56 %
    \\
  Frozen-RRR + $\ell_2^2$ ($M{=}2, m{=}2$)
     & 34.0 %
     & 73.18 %
     & 64.94 %
     & 46.17 %
     & 36.81 %
    \\
  Unshared Frozen-RRR ($M{=}1, m{=}2$)
     & 68.0 %
     & 77.74 %
     & 70.05 %
     & \textbf{52.00} %
     & 37.36 %
    \\
\midrule
  \textbf{\textsc{FlashAdapter-KV}} ($M{=}4, m{=}2$)
     & \textbf{18.0} %
     & \underline{82.57} %
     & \underline{70.69} %
     & 44.83 %
     & 36.25 %
    \\
  \textbf{\textsc{FlashAdapter-KV}} ($M{=}2, m{=}2$)
     & \textbf{34.0} %
     & \textbf{83.20} %
     & \textbf{75.46} %
     & \underline{48.33} %
     & \textbf{40.56} %
    \\
\bottomrule
\end{tabular}%
}
\end{subtable}
\par\medskip
\begin{subtable}[t]{\linewidth}
\paperTableStyle
\caption{Sub-block pooling, $\bmod\,4$ phase \& 128K steady LRU.}
\label{tab:abl_pooling}
\fitTable{%
\begin{tabular}{lccccc}
\toprule
\textbf{Pooling ($w$)} & $\mathrm{Recall}_{\mathrm{NL}}$ & \textbf{32K} $\Delta_4\downarrow$ & \textbf{64K Mod4} & \textbf{64K SCL} & \textbf{128K LRU} \\
\midrule
  Coarse Mean ($w{=}64$)
     & 26.66 %
    & --
     & 0.00 %
     & 35.80 %
    & --
    \\
  Uniform Signed Mean ($w{=}4$)
     & 69.73 %
    & --
     & 15.62 %
     & 55.85 %
    & --
    \\
  Unsigned $\ell_2^2$ ($w{=}4$, $M{=}2$)
     & 73.18 %
     & 18.75 %
     & 18.75 %
     & \underline{57.78} %
     & 64.41\% %
    \\
  Rand-Init Probe ($w{=}4$)
     & 80.68 %
    & --
     & 15.62 %
     & 53.75 %
    & --
    \\
  1-Head + Rand Probe ($w{=}4$)
     & 82.87 %
     & 25.00 %
     & 15.62 %
     & 52.95 %
     & \textbf{79.11\%} %
    \\
\midrule
  \textbf{Zero-Init Signed} ($M{=}4$, Ours)
     & 82.57 %
     & \textbf{6.25} %
     & \underline{25.00} %
     & \textbf{57.95} %
     & \underline{71.12\%} %
    \\
  \textbf{Zero-Init Signed} ($M{=}2$, Ours)
     & \textbf{83.20} %
     & \textbf{6.25} %
     & \textbf{29.69} %
     & 54.80 %
     & 69.92\% %
    \\
\bottomrule
\end{tabular}%
}
\end{subtable}
\end{table}

%% file: tables/tab_a8_paired_stats.tex
\begin{table}[!htbp]
\denseTableStyle
\caption{\textbf{Paired uncertainty and exact two-sided McNemar contingency analysis across RULER and 32K Thinking reasoning benchmarks} ($10{,}000$ paired bootstrap resamples; stratified by task for 13-task RULER macro-averages). For binary per-problem outcomes ($A$ vs.\ $B$), $(c_{10}, c_{01})$ counts discordant problems where only $A$ or only $B$ has the event (exact match for \texttt{MK3}/Pass@1; hitting the $32{,}768$-token cap for $\mathrm{Cap}_{32\mathrm{K}}$).}
\label{tab:app_paired_stats}
\fitTable{%
\begin{tabular}{llccccccc}
\toprule
\textbf{Benchmark / Metric} & $N$ & \textbf{Paired Contrast ($A$ vs.\ $B$)} & $A$ (\%) & $B$ (\%) & $\Delta_{A-B}$ (pp) & \textbf{95\% CI (pp)} & $(c_{10}, c_{01})$ & \textbf{McNemar $p$} \\
\midrule
  RULER-32K \texttt{MK3} & 50 & FA-KV M4 vs.\ \textsc{MFlashKV-Post}
     & 90.00 %
     & 46.00 %
     & $+44.00$ %
     & $[+28.00,$ %
       $+60.00]$ %
     & $(24,$ %
       $2)$ %
     & $<0.0001$ \\
  RULER-32K \texttt{MK3} & 50 & FA-KV M2 vs.\ \textsc{MFlashKV-Post}
     & 92.00 %
     & 46.00 %
     & $+46.00$ %
     & $[+32.00,$ %
       $+60.00]$ %
     & $(23,$ %
       $0)$ %
     & $<0.0001$ \\
  RULER-32K \texttt{MK3} & 50 & FA-KV M2 vs.\ \textsc{Quest}$^\dagger$
     & 92.00 %
     & 76.00 %
     & $+16.00$ %
     & $[+4.00,$ %
       $+28.00]$ %
     & $(9,$ %
       $1)$ %
     & 0.0215 %
    \\
  RULER-32K \texttt{MK3} & 50 & FA-KV M4 vs.\ Full KV
     & 90.00 %
     & 92.00 %
     & $-2.00$ %
     & $[-12.00,$ %
       $+8.00]$ %
     & $(3,$ %
       $4)$ %
     & 1.0000 %
    \\
\midrule
  RULER-32K 13-Avg & 650 & FA-KV M4 vs.\ \textsc{MFlashKV-Post}
     & 87.32 %
     & 82.44 %
     & $+4.89$ %
     & $[+3.35,$ %
       $+6.44]$ %
     & --- & --- \\
  RULER-64K 13-Avg & 650 & FA-KV M2 vs.\ \textsc{MFlashKV-Post}
     & 72.63 %
     & 69.08 %
     & $+3.55$ %
     & $[+1.88,$ %
       $+5.24]$ %
     & --- & --- \\
  RULER-64K 13-Avg & 650 & FA-KV M2 vs.\ \textsc{Quest}$^\dagger$
     & 72.63 %
     & 69.62 %
     & $+3.02$ %
     & $[+1.26,$ %
       $+4.80]$ %
     & --- & --- \\
  RULER-128K 13-Avg & 390 & FA-KV M4 vs.\ \textsc{MFlashKV-Post}
     & 68.77 %
     & 66.44 %
     & $+2.32$ %
     & $[+0.30,$ %
       $+4.44]$ %
     & --- & --- \\
  RULER-128K 13-Avg & 390 & FA-KV M4 vs.\ \textsc{Quest}$^\dagger$
     & 68.77 %
     & 60.65 %
     & $+8.12$ %
     & $[+5.29,$ %
       $+11.03]$ %
     & --- & --- \\
  RULER-128K 13-Avg & 390 & FA-KV M4 vs.\ \textsc{Quest}$_{\text{unred}}$
     & 68.77 %
     & 63.10 %
     & $+5.67$ %
     & $[+2.96,$ %
       $+8.33]$ %
     & --- & --- \\
  RULER-128K 13-Avg & 390 & FA-KV M4 vs.\ \textsc{SeerAttention-R}
     & 68.77 %
     & 28.32 %
     & $+40.44$ %
     & $[+37.69,$ %
       $+43.19]$ %
     & --- & --- \\
  RULER-128K 13-Avg & 390 & FA-KV M4 vs.\ \textsc{SparDA}$^\dagger$ ($d{=}2$)
     & 68.77 %
     & 26.29 %
     & $+42.48$ %
     & $[+39.81,$ %
       $+45.15]$ %
     & --- & --- \\
  RULER-128K 13-Avg & 390 & FA-KV M4 vs.\ Oracle Top-$k$ ($d{=}0$)
     & 68.77 %
     & 70.16 %
     & $-1.39$ %
     & $[-3.63,$ %
       $+0.93]$ %
     & --- & --- \\
  RULER-128K 13-Avg & 390 & FA-KV M4 vs.\ Full KV
     & 68.77 %
     & 71.18 %
     & $-2.41$ %
     & $[-4.84,$ %
       $-0.06]$ %
     & --- & --- \\
\midrule
  AIME-60 $\mathrm{Cap}_{32\mathrm{K}}\downarrow$ & 60 & FA-KV M4 vs.\ \textsc{SeerAttention-R}
     & 11.67 %
     & 26.67 %
     & $-15.00$ %
     & $[-25.00,$ %
       $-6.67]$ %
     & $(0,$ %
       $9)$ %
     & 0.0039 %
    \\
  AIME-60 $\mathrm{Cap}_{32\mathrm{K}}\downarrow$ & 60 & FA-KV M2 vs.\ \textsc{SeerAttention-R}
     & 13.33 %
     & 26.67 %
     & $-13.33$ %
     & $[-23.33,$ %
       $-3.33]$ %
     & $(1,$ %
       $9)$ %
     & 0.0215 %
    \\
  AIME-60 $\mathrm{Cap}_{32\mathrm{K}}\downarrow$ & 60 & FA-KV M4 vs.\ Full KV
     & 11.67 %
     & 10.00 %
     & $+1.67$ %
     & $[-5.00,$ %
       $+8.33]$ %
     & $(3,$ %
       $2)$ %
     & 1.0000 %
    \\
  AIME-60 $\mathrm{Cap}_{32\mathrm{K}}\downarrow$ & 60 & FA-KV M2 vs.\ Full KV
     & 13.33 %
     & 10.00 %
     & $+3.33$ %
     & $[-5.00,$ %
       $+11.67]$ %
     & $(4,$ %
       $2)$ %
     & 0.6875 %
    \\
\midrule
  AIME-60 Pass@1$\uparrow$ & 60 & FA-KV M2 vs.\ \textsc{Quest}$^\dagger$
     & 75.00 %
     & 66.67 %
     & $+8.33$ %
     & $[+0.00,$ %
       $+16.67]$ %
     & $(6,$ %
       $1)$ %
     & 0.1250 %
    \\
  AIME-60 Pass@1$\uparrow$ & 60 & FA-KV M2 vs.\ \textsc{MFlashKV-Post}
     & 75.00 %
     & 68.33 %
     & $+6.67$ %
     & $[+0.00,$ %
       $+15.00]$ %
     & $(5,$ %
       $1)$ %
     & 0.2188 %
    \\
  AIME-60 Pass@1$\uparrow$ & 60 & FA-KV M2 vs.\ Full KV
     & 75.00 %
     & 70.00 %
     & $+5.00$ %
     & $[-3.33,$ %
       $+13.33]$ %
     & $(5,$ %
       $2)$ %
     & 0.4531 %
    \\
  AIME-60 Pass@1$\uparrow$ & 60 & FA-KV M4 vs.\ Full KV
     & 71.67 %
     & 70.00 %
     & $+1.67$ %
     & $[-8.33,$ %
       $+11.67]$ %
     & $(5,$ %
       $4)$ %
     & 1.0000 %
    \\
\midrule
  GPQA-Diamond Pass@1$\uparrow$ & 198 & FA-KV M4 vs.\ Full KV
     & 58.08 %
     & 60.10 %
     & $-2.02$ %
     & $[-7.58,$ %
       $+4.04]$ %
     & $(16,$ %
       $20)$ %
     & 0.6177 %
    \\
  GPQA-Diamond Pass@1$\uparrow$ & 198 & FA-KV M2 vs.\ Full KV
     & 57.07 %
     & 60.10 %
     & $-3.03$ %
     & $[-9.09,$ %
       $+3.03]$ %
     & $(17,$ %
       $23)$ %
     & 0.4296 %
    \\
  GPQA-Diamond Pass@1$\uparrow$ & 198 & FA-KV M4 vs.\ \textsc{MFlashKV-Post}
     & 58.08 %
     & 61.11 %
     & $-3.03$ %
     & $[-8.08,$ %
       $+1.52]$ %
     & $(9,$ %
       $15)$ %
     & 0.3075 %
    \\
  GPQA-Diamond Pass@1$\uparrow$ & 198 & FA-KV M4 vs.\ \textsc{SeerAttention-R}
     & 58.08 %
     & 62.12 %
     & $-4.04$ %
     & $[-8.59,$ %
       $+0.51]$ %
     & $(7,$ %
       $15)$ %
     & 0.1338 %
    \\
  GPQA-Diamond Pass@1$\uparrow$ & 198 & FA-KV M2 vs.\ \textsc{SeerAttention-R}
     & 57.07 %
     & 62.12 %
     & $-5.05$ %
     & $[-9.09,$ %
       $-1.52]$ %
     & $(3,$ %
       $13)$ %
     & 0.0213 %
    \\
\midrule
  MATH-500 Pass@1$\uparrow$ & 500 & FA-KV M4 vs.\ Full KV
     & 88.20 %
     & 89.00 %
     & $-0.80$ %
     & $[-1.80,$ %
       $+0.00]$ %
     & $(1,$ %
       $5)$ %
     & 0.2188 %
    \\
  MATH-500 Pass@1$\uparrow$ & 500 & FA-KV M2 vs.\ Full KV
     & 88.00 %
     & 89.00 %
     & $-1.00$ %
     & $[-2.40,$ %
       $+0.20]$ %
     & $(3,$ %
       $8)$ %
     & 0.2266 %
    \\
  MATH-500 Pass@1$\uparrow$ & 500 & FA-KV M4 vs.\ \textsc{MFlashKV-Post}
     & 88.20 %
     & 87.80 %
     & $+0.40$ %
     & $[-0.60,$ %
       $+1.60]$ %
     & $(5,$ %
       $3)$ %
     & 0.7266 %
    \\
  MATH-500 Pass@1$\uparrow$ & 500 & FA-KV M4 vs.\ \textsc{Quest}$^\dagger$
     & 88.20 %
     & 87.40 %
     & $+0.80$ %
     & $[-0.60,$ %
       $+2.20]$ %
     & $(8,$ %
       $4)$ %
     & 0.3877 %
    \\
\bottomrule
\end{tabular}%
}
\end{table}

%% file: tables/tab2_reasoning.tex
\begin{table}[!htbp]
\paperTableStyle[2.4pt]
\caption{\textbf{Online 32K Long-CoT reasoning and budget cap-hit rates on \texttt{Qwen3-8B} Thinking mode} ($\text{max\_new\_tokens}{=}32{,}768$, single paired sampling stream; 500 MATH-500, 30 AIME 2024, 30 AIME 2025, and 198 GPQA-Diamond problems). We report Pass@1 (\%), mean generation length ($\text{Len}$, k tokens), and 32K cap-hit rate ($\text{Cap}$, \%$;$ paired CIs and McNemar tests in \cref{tab:app_paired_stats}). Best sparse: \textbf{bold}; second: \underline{underlined}.}
\label{tab:main_reasoning}
\fitTable{%
\begin{tabular}{@{}lrrrrrrrrrrrrrr@{}}\toprule
 & \textbf{Bytes} & \multicolumn{3}{c}{\textbf{MATH-500}} & \multicolumn{3}{c}{\textbf{AIME 2024}} & \multicolumn{3}{c}{\textbf{AIME 2025}} & \textbf{AIME-60} & \multicolumn{3}{c}{\textbf{GPQA-Diamond}}\\\cmidrule(lr){3-5}\cmidrule(lr){6-8}\cmidrule(lr){9-11}\cmidrule(lr){13-15}\textbf{Method} & (/tok/L) & Pass@1 & Len & Cap$\downarrow$ & Pass@1 & Len & Cap$\downarrow$ & Pass@1 & Len & Cap$\downarrow$ & Pass@1 & Pass@1 & Len & Cap$\downarrow$\\\midrule
Full KV (Dense) & -- & 89.00 %
 & 5.35 %
 & 0.20 %
 & 66.67 %
 & 16.75 %
 & 6.67 %
 & 73.33 %
 & 17.80 %
 & 13.33 %
 & 70.00 %
 & 60.10 %
 & 9.62 %
 & 1.01 %
\\
\midrule
\textsc{Quest}$^\dagger$ ($d{=}0$) & 256.0 %
 & 87.40 %
 & 5.79 %
 & 1.20 %
 & 70.00 %
 & 15.31 %
 & 13.33 %
 & 63.33 %
 & 18.03 %
 & \underline{16.67} %
 & 66.67 %
 & 58.59 %
 & 10.02 %
 & 2.53 %
\\
\textsc{SeerAttention-R} (400M) & 32.0 %
 & 87.80 %
 & 5.98 %
 & 1.60 %
 & \underline{73.33} %
 & 17.46 %
 & 23.33 %
 & 66.67 %
 & 19.05 %
 & 30.00 %
 & 70.00 %
 & \textbf{62.12} %
 & 9.53 %
 & \textbf{0.51} %
\\
\midrule
\textsc{SparDA}$^\dagger$ ($d{=}1$) & 128.0 %
 & \textbf{88.60} %
 & 5.59 %
 & \textbf{0.60} %
 & \textbf{76.67} %
 & 14.96 %
 & \underline{10.00} %
 & 63.33 %
 & 20.12 %
 & 23.33 %
 & 70.00 %
 & 60.61 %
 & 9.53 %
 & \underline{1.01} %
\\
\textsc{SparDA}$^\dagger$ ($d{=}2$) & 128.0 %
 & \underline{88.20} %
 & 5.74 %
 & \textbf{0.60} %
 & \underline{73.33} %
 & 16.57 %
 & 16.67 %
 & \textbf{73.33} %
 & 19.14 %
 & 20.00 %
 & \underline{73.33} %
 & 60.61 %
 & 9.66 %
 & 2.02 %
\\
\textsc{MFlashKV-Post} (\texttt{2-M}) & 18.0 %
 & 87.80 %
 & 5.62 %
 & \textbf{0.60} %
 & 66.67 %
 & 16.35 %
 & \underline{10.00} %
 & \underline{70.00} %
 & 18.31 %
 & \underline{16.67} %
 & 68.33 %
 & \underline{61.11} %
 & 9.28 %
 & \textbf{0.51} %
\\
\midrule
Frozen anchor ($M{=}4$) & 18.0 %
 & \textbf{88.60} %
 & 5.71 %
 & \textbf{0.60} %
 & 70.00 %
 & 16.90 %
 & 16.67 %
 & \underline{70.00} %
 & 17.71 %
 & \textbf{10.00} %
 & 70.00 %
 & 60.61 %
 & 9.44 %
 & 1.52 %
\\
\textbf{FA-KV M4} (Ours) & 18.0 %
 & \underline{88.20} %
 & 5.55 %
 & \textbf{0.60} %
 & 70.00 %
 & 16.34 %
 & 13.33 %
 & \textbf{73.33} %
 & 17.19 %
 & \textbf{10.00} %
 & 71.67 %
 & 58.08 %
 & 9.57 %
 & \textbf{0.51} %
\\
\textbf{FA-KV M2} (Ours) & 34.0 %
 & 88.00 %
 & 5.59 %
 & \underline{0.80} %
 & \textbf{76.67} %
 & 15.48 %
 & \textbf{6.67} %
 & \textbf{73.33} %
 & 17.78 %
 & 20.00 %
 & \textbf{75.00} %
 & 57.07 %
 & 9.60 %
 & \underline{1.01} %
\\
\bottomrule\end{tabular}}
\end{table}

%% file: tables/aime_seeds.tex
\begin{table}[!htbp]
\paperTableStyle[4.2pt]
\caption{\textbf{Three-seed AIME-60 sampling-stability evaluation on frozen Qwen3-8B} (seeds $0,1,2$; $60\times 3=180$ paired rollouts per method on the frozen 50M checkpoint). We report per-seed Pass@1 (\%), total solved out of 180, three-seed mean and sample SD, 32K cap-hit rate ($\mathrm{Cap}_{32\mathrm{K}}$, \%), mean generation length (k tokens), and problem-clustered paired 95\% bootstrap confidence intervals (pp) against Full KV and MFlashKV-Post.}
\label{tab:aime_seeds}
\fitTable{%
\begin{tabular}{@{}lrrrrrrrrcc@{}}\toprule
Method & Seed 0 & Seed 1 & Seed 2 & Solved & Mean & SD & $\mathrm{Cap}_{32\mathrm{K}}\downarrow$ & Len (k) & 95\% CI vs.\ Full KV & 95\% CI vs.\ Post\\\midrule
Full KV (Dense HBM) & 70.00 %
 & 70.00 %
 & 75.00 %
 & 129 %
 & 71.67 %
 & 2.89 %
 & 8.33 %
 & 16.70 %
 & -- & $[-3.89,$ %
       $+6.11]$ %
\\
\midrule
SeerAttention-R (400M) & 70.00 %
 & 70.00 %
 & 68.33 %
 & 125 %
 & 69.44 %
 & 0.96 %
 & 25.00 %
 & 17.55 %
 & $[-7.78,$ %
       $+2.78]$ %
 & $[-7.22,$ %
       $+4.46]$ %
\\
MFlashKV-Post (2-M) & 68.33 %
 & 73.33 %
 & 70.00 %
 & 127 %
 & 70.56 %
 & 2.55 %
 & 12.78 %
 & 16.86 %
 & $[-6.11,$ %
       $+3.89]$ %
 & --\\
\midrule
FA-KV M4 (Ours) & 71.67 %
 & 71.67 %
 & 66.67 %
 & 126 %
 & 70.00 %
 & 2.89 %
 & 12.78 %
 & 16.62 %
 & $[-6.11,$ %
       $+2.78]$ %
 & $[-6.11,$ %
       $+5.00]$ %
\\
FA-KV M2 (Ours) & 75.00 %
 & 76.67 %
 & 78.33 %
 & 138 %
 & 76.67 %
 & 1.67 %
 & 11.11 %
 & 16.21 %
 & $[+1.11,$ %
       $+9.44]$ %
 & $[+1.11,$ %
       $+11.12]$ %
\\
\bottomrule\end{tabular}}
\end{table}

%% file: tables/tab_a1_ruler_32k.tex
\begin{table}[!htbp]
\denseTableStyle
\caption{\textbf{Full 13-task RULER-32K breakdown} (50 examples per task on frozen \texttt{Qwen3-8B} with YaRN enabled, top-$k{=}128$ non-local pages). Best sparse 13-Avg: \textbf{bold}; second: \underline{underlined}.}
\label{tab:app_ruler_32k}
\fitTable{%
\begin{tabular}{lcccccccccccccc}
\toprule
\textbf{Method} & \textbf{S1} & \textbf{S2} & \textbf{S3} & \textbf{MK1} & \textbf{MK2} & \textbf{MK3} & \textbf{MV} & \textbf{MQ} & \textbf{VT} & \textbf{CWE} & \textbf{FWE} & \textbf{QA1} & \textbf{QA2} & \textbf{13-Avg} \\
\midrule
  Full KV
     & 100.0 %
     & 100.0 %
     & 100.0 %
     & 100.0 %
     & 98.0 %
     & 92.0 %
     & 100.0 %
     & 100.0 %
     & 62.4 %
     & 81.4 %
     & 84.0 %
     & 82.0 %
     & 56.0 %
     & 88.91 %
    \\
  Oracle Top-$k$ ($d{=}0$)
     & 100.0 %
     & 100.0 %
     & 100.0 %
     & 100.0 %
     & 98.0 %
     & 96.0 %
     & 100.0 %
     & 100.0 %
     & 64.8 %
     & 79.4 %
     & 79.3 %
     & 82.0 %
     & 58.0 %
     & 89.04 %
    \\
\midrule
  \textsc{Quest}$^\dagger$
     & 100.0 %
     & 100.0 %
     & 100.0 %
     & 100.0 %
     & 98.0 %
     & 76.0 %
     & 100.0 %
     & 100.0 %
     & 65.6 %
     & 70.0 %
     & 82.0 %
     & 84.0 %
     & 54.0 %
     & 86.89 %
    \\
  \textsc{Quest}$_{\text{unred}}$
     & 100.0 %
     & 98.0 %
     & 100.0 %
     & 100.0 %
     & 98.0 %
     & 80.0 %
     & 100.0 %
     & 100.0 %
     & 64.0 %
     & 74.0 %
     & 82.7 %
     & 84.0 %
     & 54.0 %
     & 87.28 %
    \\
  \textsc{SeerAttention-R} (400M)
     & 100.0 %
     & 88.0 %
     & 84.0 %
     & 86.0 %
     & 56.0 %
     & 8.0 %
     & 76.0 %
     & 94.0 %
     & 43.6 %
     & 17.2 %
     & 84.0 %
     & 70.0 %
     & 50.0 %
     & 65.91 %
    \\
  \textsc{SparDA}$^\dagger$ ($d{=}1$)
     & 100.0 %
     & 46.0 %
     & 94.0 %
     & 84.0 %
     & 24.0 %
     & 2.0 %
     & 87.0 %
     & 87.0 %
     & 61.6 %
     & 21.8 %
     & 84.0 %
     & 54.0 %
     & 52.0 %
     & 61.34 %
    \\
  \textsc{SparDA}$^\dagger$ ($d{=}2$)
     & 100.0 %
     & 46.0 %
     & 98.0 %
     & 72.0 %
     & 6.0 %
     & 0.0 %
     & 78.0 %
     & 85.5 %
     & 58.8 %
     & 25.0 %
     & 85.3 %
     & 56.0 %
     & 50.0 %
     & 58.51 %
    \\
  \textsc{MFlashKV-Post}
     & 100.0 %
     & 98.0 %
     & 100.0 %
     & 100.0 %
     & 94.0 %
     & 46.0 %
     & 100.0 %
     & 100.0 %
     & 67.2 %
     & 49.8 %
     & 80.7 %
     & 82.0 %
     & 54.0 %
     & 82.44 %
    \\
\midrule
  Frozen anchor ($M{=}4$)
     & 100.0 %
     & 98.0 %
     & 100.0 %
     & 100.0 %
     & 94.0 %
     & 90.0 %
     & 100.0 %
     & 100.0 %
     & 65.2 %
     & 56.6 %
     & 78.7 %
     & 86.0 %
     & 56.0 %
     & 86.50 %
    \\
  \textbf{\textsc{FlashAdapter-KV}} ($M{=}4$)
     & 100.0 %
     & 100.0 %
     & 100.0 %
     & 100.0 %
     & 96.0 %
     & 90.0 %
     & 100.0 %
     & 100.0 %
     & 62.8 %
     & 62.4 %
     & 82.0 %
     & 86.0 %
     & 56.0 %
     & \textbf{87.32} %
    \\
  \textbf{\textsc{FlashAdapter-KV}} ($M{=}2$)
     & 100.0 %
     & 100.0 %
     & 100.0 %
     & 100.0 %
     & 98.0 %
     & 92.0 %
     & 100.0 %
     & 100.0 %
     & 63.2 %
     & 61.2 %
     & 80.7 %
     & 84.0 %
     & 56.0 %
     & \underline{87.31} %
    \\
\bottomrule
\end{tabular}%
}
\end{table}

%% file: tables/tab_a2_ruler_64k.tex
\begin{table}[!htbp]
\denseTableStyle
\caption{\textbf{Full 13-task RULER-64K breakdown} (50 examples per task on frozen \texttt{Qwen3-8B} with YaRN enabled, top-$k{=}128$ non-local pages). Best sparse 13-Avg: \textbf{bold}; second: \underline{underlined}.}
\label{tab:app_ruler_64k}
\fitTable{%
\begin{tabular}{lcccccccccccccc}
\toprule
\textbf{Method} & \textbf{S1} & \textbf{S2} & \textbf{S3} & \textbf{MK1} & \textbf{MK2} & \textbf{MK3} & \textbf{MV} & \textbf{MQ} & \textbf{VT} & \textbf{CWE} & \textbf{FWE} & \textbf{QA1} & \textbf{QA2} & \textbf{13-Avg} \\
\midrule
  Full KV
     & 100.0 %
     & 96.0 %
     & 100.0 %
     & 98.0 %
     & 42.0 %
     & 16.0 %
     & 100.0 %
     & 97.0 %
     & 56.4 %
     & 62.0 %
     & 90.0 %
     & 74.0 %
     & 44.0 %
     & 75.03 %
    \\
  Oracle Top-$k$ ($d{=}0$)
     & 100.0 %
     & 98.0 %
     & 100.0 %
     & 94.0 %
     & 40.0 %
     & 18.0 %
     & 98.5 %
     & 96.0 %
     & 58.0 %
     & 66.0 %
     & 88.7 %
     & 74.0 %
     & 46.0 %
     & 75.17 %
    \\
\midrule
  \textsc{Quest}$^\dagger$
     & 100.0 %
     & 92.0 %
     & 96.0 %
     & 92.0 %
     & 32.0 %
     & 0.0 %
     & 90.5 %
     & 96.0 %
     & 52.8 %
     & 50.4 %
     & 89.3 %
     & 72.0 %
     & 42.0 %
     & 69.62 %
    \\
  \textsc{Quest}$_{\text{unred}}$
     & 100.0 %
     & 96.0 %
     & 96.0 %
     & 96.0 %
     & 28.0 %
     & 2.0 %
     & 91.5 %
     & 95.0 %
     & 55.2 %
     & 56.8 %
     & 88.0 %
     & 72.0 %
     & 44.0 %
     & 70.81 %
    \\
  \textsc{SeerAttention-R} (400M)
     & 98.0 %
     & 52.0 %
     & 60.0 %
     & 64.0 %
     & 14.0 %
     & 0.0 %
     & 42.5 %
     & 61.0 %
     & 44.0 %
     & 6.0 %
     & 92.0 %
     & 62.0 %
     & 38.0 %
     & 48.73 %
    \\
  \textsc{SparDA}$^\dagger$ ($d{=}1$)
     & 100.0 %
     & 44.0 %
     & 82.0 %
     & 60.0 %
     & 0.0 %
     & 0.0 %
     & 50.5 %
     & 63.0 %
     & 52.4 %
     & 3.8 %
     & 93.3 %
     & 54.0 %
     & 38.0 %
     & 49.31 %
    \\
  \textsc{SparDA}$^\dagger$ ($d{=}2$)
     & 100.0 %
     & 28.0 %
     & 82.0 %
     & 46.0 %
     & 0.0 %
     & 0.0 %
     & 37.5 %
     & 53.5 %
     & 51.6 %
     & 2.8 %
     & 92.7 %
     & 50.0 %
     & 36.0 %
     & 44.62 %
    \\
  \textsc{MFlashKV-Post}
     & 100.0 %
     & 96.0 %
     & 100.0 %
     & 96.0 %
     & 18.0 %
     & 6.0 %
     & 98.5 %
     & 97.0 %
     & 57.2 %
     & 21.4 %
     & 86.0 %
     & 76.0 %
     & 46.0 %
     & 69.08 %
    \\
\midrule
  Frozen anchor ($M{=}4$)
     & 100.0 %
     & 100.0 %
     & 100.0 %
     & 94.0 %
     & 30.0 %
     & 8.0 %
     & 96.0 %
     & 97.0 %
     & 55.6 %
     & 52.0 %
     & 87.3 %
     & 76.0 %
     & 40.0 %
     & \underline{72.00} %
    \\
  \textbf{\textsc{FlashAdapter-KV}} ($M{=}4$)
     & 100.0 %
     & 100.0 %
     & 100.0 %
     & 94.0 %
     & 34.0 %
     & 14.0 %
     & 96.0 %
     & 97.5 %
     & 54.0 %
     & 34.6 %
     & 89.3 %
     & 72.0 %
     & 42.0 %
     & 71.34 %
    \\
  \textbf{\textsc{FlashAdapter-KV}} ($M{=}2$)
     & 100.0 %
     & 100.0 %
     & 100.0 %
     & 94.0 %
     & 40.0 %
     & 12.0 %
     & 96.5 %
     & 97.0 %
     & 54.8 %
     & 44.6 %
     & 89.3 %
     & 72.0 %
     & 44.0 %
     & \textbf{72.63} %
    \\
\bottomrule
\end{tabular}%
}
\end{table}

%% file: tables/tab_a3_ruler_128k.tex
\begin{table}[!htbp]
\denseTableStyle
\caption{\textbf{Full 13-task RULER-128K breakdown} (30 examples per task on frozen \texttt{Qwen3-8B} with YaRN enabled, top-$k{=}128$ non-local pages). Best sparse 13-Avg: \textbf{bold}; second: \underline{underlined}.}
\label{tab:app_ruler_128k}
\fitTable{%
\begin{tabular}{lcccccccccccccc}
\toprule
\textbf{Method} & \textbf{S1} & \textbf{S2} & \textbf{S3} & \textbf{MK1} & \textbf{MK2} & \textbf{MK3} & \textbf{MV} & \textbf{MQ} & \textbf{VT} & \textbf{CWE} & \textbf{FWE} & \textbf{QA1} & \textbf{QA2} & \textbf{13-Avg} \\
\midrule
  Full KV
     & 100.0 %
     & 100.0 %
     & 100.0 %
     & 86.7 %
     & 40.0 %
     & 10.0 %
     & 90.0 %
     & 94.2 %
     & 51.3 %
     & 34.3 %
     & 82.2 %
     & 83.3 %
     & 53.3 %
     & 71.18 %
    \\
  Oracle Top-$k$ ($d{=}0$)
     & 100.0 %
     & 100.0 %
     & 100.0 %
     & 90.0 %
     & 43.3 %
     & 6.7 %
     & 84.2 %
     & 90.0 %
     & 52.0 %
     & 40.3 %
     & 75.6 %
     & 80.0 %
     & 50.0 %
     & 70.16 %
    \\
\midrule
  \textsc{Quest}$^\dagger$
     & 100.0 %
     & 63.3 %
     & 100.0 %
     & 90.0 %
     & 30.0 %
     & 0.0 %
     & 65.0 %
     & 79.2 %
     & 48.0 %
     & 27.3 %
     & 82.2 %
     & 56.7 %
     & 46.7 %
     & 60.65 %
    \\
  \textsc{Quest}$_{\text{unred}}$
     & 100.0 %
     & 70.0 %
     & 96.7 %
     & 90.0 %
     & 30.0 %
     & 0.0 %
     & 69.2 %
     & 85.0 %
     & 48.0 %
     & 30.3 %
     & 84.4 %
     & 66.7 %
     & 50.0 %
     & 63.10 %
    \\
  \textsc{SeerAttention-R} (400M)
     & 100.0 %
     & 6.7 %
     & 23.3 %
     & 10.0 %
     & 0.0 %
     & 0.0 %
     & 7.5 %
     & 10.8 %
     & 30.0 %
     & 1.0 %
     & 92.2 %
     & 43.3 %
     & 43.3 %
     & 28.32 %
    \\
  \textsc{SparDA}$^\dagger$ ($d{=}1$)
     & 100.0 %
     & 3.3 %
     & 13.3 %
     & 6.7 %
     & 0.0 %
     & 0.0 %
     & 6.7 %
     & 9.2 %
     & 48.7 %
     & 0.7 %
     & 88.9 %
     & 46.7 %
     & 36.7 %
     & 27.75 %
    \\
  \textsc{SparDA}$^\dagger$ ($d{=}2$)
     & 100.0 %
     & 3.3 %
     & 23.3 %
     & 3.3 %
     & 0.0 %
     & 0.0 %
     & 5.0 %
     & 7.5 %
     & 43.3 %
     & 0.3 %
     & 88.9 %
     & 30.0 %
     & 36.7 %
     & 26.29 %
    \\
  \textsc{MFlashKV-Post}
     & 100.0 %
     & 96.7 %
     & 100.0 %
     & 93.3 %
     & 10.0 %
     & 0.0 %
     & 91.7 %
     & 95.0 %
     & 47.3 %
     & 8.7 %
     & 84.4 %
     & 83.3 %
     & 53.3 %
     & 66.44 %
    \\
\midrule
  Frozen anchor ($M{=}4$)
     & 100.0 %
     & 96.7 %
     & 100.0 %
     & 90.0 %
     & 13.3 %
     & 0.0 %
     & 86.7 %
     & 90.8 %
     & 52.7 %
     & 23.7 %
     & 86.7 %
     & 73.3 %
     & 43.3 %
     & 65.94 %
    \\
  \textbf{\textsc{FlashAdapter-KV}} ($M{=}4$)
     & 100.0 %
     & 100.0 %
     & 100.0 %
     & 96.7 %
     & 16.7 %
     & 0.0 %
     & 94.2 %
     & 95.8 %
     & 51.3 %
     & 22.7 %
     & 83.3 %
     & 86.7 %
     & 46.7 %
     & \textbf{68.77} %
    \\
  \textbf{\textsc{FlashAdapter-KV}} ($M{=}2$)
     & 100.0 %
     & 96.7 %
     & 96.7 %
     & 96.7 %
     & 23.3 %
     & 0.0 %
     & 92.5 %
     & 93.3 %
     & 51.3 %
     & 25.0 %
     & 87.8 %
     & 76.7 %
     & 46.7 %
     & \underline{68.20} %
    \\
\bottomrule
\end{tabular}%
}
\end{table}

%% file: tables/tab_a4_longbench_pg19.tex
\begin{table}[!htbp]
\denseTableStyle
\caption{\textbf{Full 16-dataset LongBench breakdown (1,600 examples) and PG-19 sliding-tail perplexity across 32K--128K} on frozen \texttt{Qwen3-8B}.}
\label{tab:app_longbench_pg19}
\fitTable{%
\begin{tabular}{lcccccccccc}
\toprule
\textbf{Method (LB 1--10)} & \textbf{NarrQA} & \textbf{Qasper} & \textbf{MFQA} & \textbf{Hotpot} & \textbf{2Wiki} & \textbf{MuSiQ} & \textbf{GovRep} & \textbf{QMSum} & \textbf{MNews} & \textbf{TREC} \\
\midrule
  Full KV
     & 27.0 %
     & 47.2 %
     & 54.2 %
     & 59.0 %
     & 37.9 %
     & 33.8 %
     & 34.1 %
     & 24.2 %
     & 24.8 %
     & 65.0 %
    \\
  Oracle Top-$k$ ($d{=}0$)
     & 26.8 %
     & 47.0 %
     & 54.8 %
     & 59.0 %
     & 37.6 %
     & 34.1 %
     & 34.0 %
     & 24.3 %
     & 24.9 %
     & 65.0 %
    \\
\midrule
  \textsc{Quest}$^\dagger$
     & 28.0 %
     & 47.4 %
     & 54.7 %
     & 58.5 %
     & 37.6 %
     & 34.0 %
     & 33.6 %
     & 24.4 %
     & 25.0 %
     & 65.0 %
    \\
  \textsc{Quest}$_{\text{unred}}$
     & 28.0 %
     & 47.3 %
     & 54.5 %
     & 59.0 %
     & 37.9 %
     & 34.3 %
     & 33.9 %
     & 24.2 %
     & 24.8 %
     & 65.0 %
    \\
  \textsc{SeerAttention-R} (400M)
     & 26.7 %
     & 47.0 %
     & 54.9 %
     & 59.2 %
     & 37.6 %
     & 33.9 %
     & 32.9 %
     & 23.5 %
     & 24.9 %
     & 64.0 %
    \\
  \textsc{SparDA}$^\dagger$ ($d{=}1$)
     & 26.3 %
     & 47.1 %
     & 54.6 %
     & 57.9 %
     & 37.9 %
     & 32.7 %
     & 32.4 %
     & 23.4 %
     & 24.8 %
     & 63.0 %
    \\
  \textsc{SparDA}$^\dagger$ ($d{=}2$)
     & 26.9 %
     & 47.2 %
     & 54.5 %
     & 57.3 %
     & 37.2 %
     & 31.7 %
     & 32.5 %
     & 23.1 %
     & 24.8 %
     & 63.0 %
    \\
  \textsc{MFlashKV-Post}
     & 28.4 %
     & 47.1 %
     & 54.1 %
     & 59.0 %
     & 37.9 %
     & 33.4 %
     & 34.0 %
     & 24.6 %
     & 25.0 %
     & 65.0 %
    \\
\midrule
  Frozen anchor ($M{=}4$)
     & 27.8 %
     & 47.2 %
     & 54.5 %
     & 58.9 %
     & 38.3 %
     & 32.8 %
     & 33.7 %
     & 24.4 %
     & 25.0 %
     & 64.0 %
    \\
  \textbf{\textsc{FlashAdapter-KV}} ($M{=}4$)
     & 27.8 %
     & 47.6 %
     & 54.5 %
     & 57.9 %
     & 37.6 %
     & 33.6 %
     & 34.0 %
     & 24.1 %
     & 24.7 %
     & 65.0 %
    \\
  \textbf{\textsc{FlashAdapter-KV}} ($M{=}2$)
     & 27.1 %
     & 47.3 %
     & 54.5 %
     & 59.5 %
     & 37.6 %
     & 34.3 %
     & 34.1 %
     & 24.5 %
     & 25.0 %
     & 64.0 %
    \\
\bottomrule
\end{tabular}%
}
\par\vspace{4pt}
\fitTable{%
\begin{tabular}{lcccccccccc}
\toprule
\textbf{Method (LB 11--16 \& PG-19)} & \textbf{Trivia} & \textbf{SAMSum} & \textbf{PCount} & \textbf{PRet} & \textbf{LCC} & \textbf{RepoB} & \textbf{LB-Avg} & \textbf{PG-32K} & \textbf{PG-64K} & \textbf{PG-128K} \\
\midrule
  Full KV
     & 89.2 %
     & 44.9 %
     & 2.0 %
     & 100.0 %
     & 57.3 %
     & 49.9 %
     & 46.91 %
     & 18.61 %
     & 18.06 %
     & 15.63 %
    \\
  Oracle Top-$k$ ($d{=}0$)
     & 89.2 %
     & 46.1 %
     & 2.0 %
     & 100.0 %
     & 57.3 %
     & 49.5 %
     & 46.98 %
     & 19.36 %
     & 19.84 %
     & 17.25 %
    \\
\midrule
  \textsc{Quest}$^\dagger$
     & 89.2 %
     & 45.7 %
     & 2.0 %
     & 100.0 %
     & 56.6 %
     & 51.0 %
     & 47.05 %
     & 19.53 %
     & 20.02 %
     & 17.57 %
    \\
  \textsc{Quest}$_{\text{unred}}$
     & 89.2 %
     & 45.7 %
     & 1.0 %
     & 100.0 %
     & 57.3 %
     & 49.5 %
     & 46.98 %
     & 19.46 %
     & 19.82 %
     & 17.34 %
    \\
  \textsc{SeerAttention-R} (400M)
     & 89.2 %
     & 44.9 %
     & 2.0 %
     & 100.0 %
     & 56.6 %
     & 49.0 %
     & 46.64 %
     & 20.00 %
     & 20.24 %
     & 18.46 %
    \\
  \textsc{SparDA}$^\dagger$ ($d{=}1$)
     & 89.2 %
     & 45.5 %
     & 1.0 %
     & 100.0 %
     & 57.1 %
     & 49.9 %
     & 46.43 %
     & 19.93 %
     & 20.75 %
     & 18.53 %
    \\
  \textsc{SparDA}$^\dagger$ ($d{=}2$)
     & 89.2 %
     & 45.2 %
     & 1.0 %
     & 97.0 %
     & 57.1 %
     & 49.5 %
     & 46.09 %
     & 19.93 %
     & 20.80 %
     & 18.55 %
    \\
  \textsc{MFlashKV-Post}
     & 89.2 %
     & 45.5 %
     & 3.0 %
     & 100.0 %
     & 57.3 %
     & 50.3 %
     & 47.11 %
     & 19.42 %
     & 19.93 %
     & 17.33 %
    \\
\midrule
  Frozen anchor ($M{=}4$)
     & 89.2 %
     & 44.8 %
     & 3.0 %
     & 100.0 %
     & 57.3 %
     & 50.4 %
     & 46.97 %
     & 19.76 %
     & 20.44 %
     & 18.20 %
    \\
  \textbf{\textsc{FlashAdapter-KV}} ($M{=}4$)
     & 89.2 %
     & 45.0 %
     & 2.0 %
     & 100.0 %
     & 57.3 %
     & 50.8 %
     & 46.95 %
     & 19.42 %
     & 19.91 %
     & 17.38 %
    \\
  \textbf{\textsc{FlashAdapter-KV}} ($M{=}2$)
     & 89.2 %
     & 45.6 %
     & 2.0 %
     & 100.0 %
     & 57.3 %
     & 50.3 %
     & 47.03 %
     & 19.43 %
     & 19.92 %
     & 17.41 %
    \\
\bottomrule
\end{tabular}%
}
\end{table}

%% file: tables/nvme_latency.tex
\begin{table}[!htbp]
\paperTableStyle[4.2pt]
\caption{\textbf{Per-step latency decomposition and tail percentiles at 128K on physical NVMe} (RTX 6000D, FP8 offloaded KV, steps 33--512 over three trials). Idx includes GPU index updates and selection plus CPU cache management (LRU). Residual overhead is $\max(0,\,\text{Step}-\text{No I/O}-\text{Idx})$, using the fixed-slot no-I/O reference. $\text{BW}$ reports achieved application read bandwidth (GiB/s).}
\label{tab:nvme_latency}
\fitTable{%
\begin{tabular}{@{}llrrrrrrrrr@{}}\toprule
$B$ & Method & Step (ms) & P50 & P95 & P99 & Idx (ms) & LRU (ms) & Resid. (ms) & BW (GiB/s) & tok/s\\\midrule
8 & No I/O reference & 38.94 %
 & 38.88 %
 & 41.21 %
 & 44.21 %
 & 0.00 %
 & 0.00 %
 & 0.00 %
 & 0.00 %
 & 205.47 %
\\
 & Quest$^\dagger$ ($d=0$, sync) & 299.86 %
 & 298.38 %
 & 321.08 %
 & 340.83 %
 & 46.72 %
 & 13.11 %
 & 214.20 %
 & 0.87 %
 & 26.68 %
\\
 & SeerAttention-R ($d=0$, sync) & 265.12 %
 & 265.36 %
 & 302.17 %
 & 329.40 %
 & 70.50 %
 & 11.91 %
 & 155.67 %
 & 0.42 %
 & 30.18 %
\\
 & Janus-style ($d=2$ spec + $d=0$ sync) & 396.62 %
 & 383.58 %
 & 454.43 %
 & 480.89 %
 & 91.46 %
 & 21.82 %
 & 266.22 %
 & 3.01 %
 & 20.25 %
\\
 & SparDA$^\dagger$ ($d=1$, async) & 92.26 %
 & 90.93 %
 & 100.27 %
 & 119.61 %
 & 20.65 %
 & 4.24 %
 & 32.67 %
 & 1.65 %
 & 86.72 %
\\
 & SparDA$^\dagger$ ($d=2$, async) & 87.30 %
 & 86.64 %
 & 93.43 %
 & 95.14 %
 & 20.82 %
 & 4.01 %
 & 27.54 %
 & 1.86 %
 & 91.64 %
\\
 & MFlashKV-Post (2-M, async) & 106.01 %
 & 102.30 %
 & 131.45 %
 & 150.21 %
 & 23.82 %
 & 4.67 %
 & 43.25 %
 & 2.07 %
 & 75.50 %
\\
 & FA-KV M4 (2-M, async) & 100.47 %
 & 98.95 %
 & 116.12 %
 & 130.15 %
 & 20.90 %
 & 4.93 %
 & 40.63 %
 & 2.65 %
 & 79.65 %
\\
 & FA-KV M2 (2-M, async) & 113.63 %
 & 111.38 %
 & 135.07 %
 & 148.75 %
 & 25.11 %
 & 5.37 %
 & 49.58 %
 & 2.71 %
 & 70.60 %
\\
\midrule
32 & No I/O reference & 120.23 %
 & 120.18 %
 & 120.44 %
 & 121.12 %
 & 0.00 %
 & 0.00 %
 & 0.00 %
 & 0.00 %
 & 266.16 %
\\
 & Quest$^\dagger$ ($d=0$, sync) & OOM & -- & -- & -- & -- & -- & -- & -- & --\\
 & SeerAttention-R ($d=0$, sync) & 362.27 %
 & 356.49 %
 & 413.50 %
 & 442.88 %
 & 63.96 %
 & 13.40 %
 & 178.08 %
 & 1.03 %
 & 88.86 %
\\
 & Janus-style ($d=2$ spec + $d=0$ sync) & OOM & -- & -- & -- & -- & -- & -- & -- & --\\
 & SparDA$^\dagger$ ($d=1$, async) & 277.45 %
 & 278.07 %
 & 301.51 %
 & 312.12 %
 & 32.14 %
 & 11.78 %
 & 125.08 %
 & 2.69 %
 & 115.36 %
\\
 & SparDA$^\dagger$ ($d=2$, async) & 229.12 %
 & 228.73 %
 & 250.07 %
 & 263.56 %
 & 29.98 %
 & 9.55 %
 & 78.90 %
 & 2.93 %
 & 139.67 %
\\
 & MFlashKV-Post (2-M, async) & 326.20 %
 & 322.13 %
 & 365.18 %
 & 379.31 %
 & 26.88 %
 & 14.15 %
 & 179.09 %
 & 2.75 %
 & 98.22 %
\\
 & FA-KV M4 (2-M, async) & 370.16 %
 & 369.98 %
 & 403.30 %
 & 416.54 %
 & 46.24 %
 & 17.61 %
 & 203.69 %
 & 3.26 %
 & 86.45 %
\\
 & FA-KV M2 (2-M, async) & 380.05 %
 & 377.72 %
 & 426.60 %
 & 442.36 %
 & 50.03 %
 & 17.95 %
 & 209.80 %
 & 3.28 %
 & 84.25 %
\\
\bottomrule\end{tabular}}
\end{table}

%% file: tables/paired.tex
\begin{table}[!htbp]
\paperTableStyle[4pt]
\caption{\textbf{Same-selector 2-M scheduling with FA-KV M4.} Step measures full decode time; Wait measures compute-stream time at the synchronization points. Speedup is the within-pair Async/Sync throughput ratio (mean and sample SD).}
\label{tab:paired}
\fitTable{%
\begin{tabular}{@{}lrrrrrrrrrrr@{}}\toprule
&&&&\multicolumn{2}{c}{Step (ms)}&\multicolumn{2}{c}{Wait (ms)}&\multicolumn{2}{c}{Throughput (tok/s)}&\multicolumn{2}{c}{Speedup ($\times$)}\\\cmidrule(lr){5-6}\cmidrule(lr){7-8}\cmidrule(lr){9-10}\cmidrule(lr){11-12}Context & $B$ & Pairs & MiB/step & Sync & Async & Sync & Async & Sync & Async & Mean & SD\\\midrule
64K & 1 & 5 %
 & 31.07 %
 & 191.42 %
 & 67.56 %
 & 27.83 %
 & 1.13 %
 & 5.22 %
 & 14.84 %
 & 2.84 %
 & 0.15 %
\\
64K & 8 & 3 %
 & 247.42 %
 & 301.12 %
 & 89.32 %
 & 95.81 %
 & 7.94 %
 & 26.58 %
 & 89.58 %
 & 3.37 %
 & 0.14 %
\\
64K & 32 & 3 %
 & 1039.33 %
 & 596.10 %
 & 299.29 %
 & 349.83 %
 & 74.88 %
 & 53.68 %
 & 106.92 %
 & 1.99 %
 & 0.02 %
\\
128K & 1 & 5 %
 & 9.17 %
 & 135.73 %
 & 66.03 %
 & 17.55 %
 & 1.09 %
 & 7.37 %
 & 15.23 %
 & 2.07 %
 & 0.18 %
\\
128K & 8 & 3 %
 & 272.12 %
 & 317.87 %
 & 99.85 %
 & 102.73 %
 & 9.83 %
 & 25.17 %
 & 80.13 %
 & 3.18 %
 & 0.03 %
\\
128K & 32 & 3 %
 & 1235.71 %
 & 692.62 %
 & 355.36 %
 & 414.19 %
 & 98.55 %
 & 46.20 %
 & 90.05 %
 & 1.95 %
 & 0.02 %
\\
\bottomrule\end{tabular}}
\end{table}

%% file: tables/tab_a7_vram_budget.tex
\begin{table}[!htbp]
\paperTableStyle[5pt]
\caption{\textbf{128K GPU memory budget and measured peaks (GiB).} Analytical KV/index tensors (two dense layers including 512 decode tokens, 256-page hot cache, 528-token sink/local window, and 128K prompt index) versus measured peak allocated memory including frozen backbone weights, adapters and runtime workspaces.}
\label{tab:tab_a7_vram_budget}
\fitTable{%
\begin{tabular}{@{}rrrrrrrrrr@{}}\toprule
$B$ & Dense KV & Hot KV & Sink/local & M4 idx & M2 idx & M4 KV sum & M2 KV sum & M4 peak & M2 peak\\\midrule
8 & 8.031 %
 & 2.125 %
 & 0.548 %
 & 0.598 %
 & 1.129 %
 & 11.302 %
 & 11.833 %
 & 29.705 %
 & 30.240 %
\\
32 & 32.125 %
 & 8.500 %
 & 2.191 %
 & 2.391 %
 & 4.516 %
 & 45.207 %
 & 47.332 %
 & 64.635 %
 & 66.774 %
\\
\bottomrule\end{tabular}}
\end{table}

%% file: tables/check.tex
\begin{table}[!htbp]
\paperTableStyle
\caption{\textbf{Bit-exactness verification of physical FP8 NVMe reads against in-memory FP8 replay.} Teacher-forced decode steps comparing selected page IDs, maximum absolute attention and logit differences, and top-1 token agreement.}
\label{tab:check}
\fitTable{%
\begin{tabular}{@{}lrrrrr@{}}\toprule
Length, group & Steps & Page mismatches & Attention max $|\Delta|$ & Logits max $|\Delta|$ & Top-1 agreement\\\midrule
32K, M4 & 320 %
 & 0 %
 & 0 %
 & 0 %
 & 1 %
\\
32K, M2 & 320 %
 & 0 %
 & 0 %
 & 0 %
 & 1 %
\\
128K, M4 & 320 %
 & 0 %
 & 0 %
 & 0 %
 & 1 %
\\
128K, M2 & 320 %
 & 0 %
 & 0 %
 & 0 %
 & 1 %
\\
\bottomrule\end{tabular}}
\end{table}

%% file: tables/matrix.tex
\begin{table}[!htbp]
\paperTableStyle[4.5pt]
\caption{\textbf{Steady-state NVMe decoding throughput matrix (tok/s).} For each completed configuration, we report the mean and sample SD across three trials using steps 33--512 of each trial. Full KV runs in GPU memory; No I/O bypasses disk transfers on the sparse path.}
\label{tab:matrix}
\fitTable{%
\begin{tabular}{@{}llrrrrrrrrrr@{}}\toprule
 & &\multicolumn{2}{c}{$B=1$} &\multicolumn{2}{c}{$B=4$} &\multicolumn{2}{c}{$B=8$} &\multicolumn{2}{c}{$B=16$} &\multicolumn{2}{c}{$B=32$}\\Length & Method & Mean & SD & Mean & SD & Mean & SD & Mean & SD & Mean & SD\\\midrule
32K & Full KV (GPU) & 35.90 %
 & 4.50 %
 & 122.99 %
 & 2.35 %
 & 172.19 %
 & 0.44 %
 & OOM & -- & OOM & --\\
 & Quest$^\dagger$ & 5.24 %
 & 0.02 %
 & 18.27 %
 & 0.05 %
 & 32.81 %
 & 0.21 %
 & 55.57 %
 & 1.07 %
 & 82.24 %
 & 0.20 %
\\
 & SeerAttention-R & 7.33 %
 & 0.19 %
 & 19.20 %
 & 0.67 %
 & 35.55 %
 & 0.18 %
 & 65.96 %
 & 2.19 %
 & 109.51 %
 & 0.58 %
\\
 & Janus-style & 4.47 %
 & 0.03 %
 & 13.71 %
 & 0.19 %
 & 24.67 %
 & 2.03 %
 & 35.59 %
 & 0.31 %
 & 39.52 %
 & 0.06 %
\\
 & SparDA$^\dagger$ ($d=1$) & 15.05 %
 & 0.94 %
 & 54.37 %
 & 1.08 %
 & 104.23 %
 & 0.95 %
 & 169.64 %
 & 1.25 %
 & 198.99 %
 & 1.77 %
\\
 & SparDA$^\dagger$ ($d=2$) & 18.00 %
 & 0.45 %
 & 63.20 %
 & 9.59 %
 & 128.40 %
 & 4.06 %
 & 185.28 %
 & 0.78 %
 & 227.70 %
 & 0.42 %
\\
 & Post & 17.36 %
 & 0.16 %
 & 62.18 %
 & 5.19 %
 & 96.73 %
 & 0.57 %
 & 143.40 %
 & 0.49 %
 & 164.98 %
 & 0.26 %
\\
 & FA-KV M4 & 17.73 %
 & 0.70 %
 & 68.93 %
 & 0.51 %
 & 100.62 %
 & 1.32 %
 & 132.34 %
 & 0.64 %
 & 143.36 %
 & 7.48 %
\\
 & FA-KV M2 & 16.99 %
 & 1.08 %
 & 67.73 %
 & 0.55 %
 & 99.20 %
 & 0.90 %
 & 129.99 %
 & 2.18 %
 & 139.81 %
 & 7.13 %
\\
 & No I/O & 28.32 %
 & 1.97 %
 & 130.44 %
 & 20.89 %
 & 227.68 %
 & 28.62 %
 & 306.25 %
 & 0.53 %
 & 349.58 %
 & 0.11 %
\\
\midrule
64K & Full KV (GPU) & 35.55 %
 & 0.34 %
 & 85.78 %
 & 0.11 %
 & OOM & -- & OOM & -- & OOM & --\\
 & Quest$^\dagger$ & 5.14 %
 & 0.16 %
 & 16.71 %
 & 0.10 %
 & 28.84 %
 & 0.05 %
 & 45.43 %
 & 0.24 %
 & 60.88 %
 & 0.26 %
\\
 & SeerAttention-R & 6.27 %
 & 0.16 %
 & 17.13 %
 & 0.05 %
 & 31.41 %
 & 0.31 %
 & 57.10 %
 & 0.42 %
 & 88.95 %
 & 0.33 %
\\
 & Janus-style & 4.28 %
 & 0.03 %
 & 12.34 %
 & 0.06 %
 & 21.19 %
 & 0.07 %
 & 28.91 %
 & 0.22 %
 & 30.44 %
 & 0.45 %
\\
 & SparDA$^\dagger$ ($d=1$) & 13.78 %
 & 1.38 %
 & 51.14 %
 & 2.11 %
 & 91.67 %
 & 1.61 %
 & 119.75 %
 & 1.90 %
 & 133.49 %
 & 3.79 %
\\
 & SparDA$^\dagger$ ($d=2$) & 16.57 %
 & 0.42 %
 & 59.72 %
 & 4.43 %
 & 100.91 %
 & 3.01 %
 & 149.03 %
 & 2.47 %
 & 169.32 %
 & 2.21 %
\\
 & Post & 15.79 %
 & 0.45 %
 & 55.54 %
 & 5.08 %
 & 88.45 %
 & 4.94 %
 & 101.90 %
 & 2.09 %
 & 119.43 %
 & 1.25 %
\\
 & FA-KV M4 & 16.16 %
 & 1.53 %
 & 60.89 %
 & 3.26 %
 & 88.05 %
 & 0.60 %
 & 96.83 %
 & 0.98 %
 & 104.69 %
 & 1.24 %
\\
 & FA-KV M2 & 16.04 %
 & 1.21 %
 & 55.06 %
 & 6.01 %
 & 81.17 %
 & 1.22 %
 & 95.48 %
 & 0.87 %
 & 102.85 %
 & 2.13 %
\\
 & No I/O & 28.45 %
 & 3.62 %
 & 96.80 %
 & 1.62 %
 & 195.95 %
 & 3.81 %
 & 287.68 %
 & 0.86 %
 & 316.19 %
 & 0.64 %
\\
\midrule
128K & Full KV (GPU) & 31.19 %
 & 0.36 %
 & OOM & -- & OOM & -- & OOM & -- & OOM & --\\
 & Quest$^\dagger$ & 5.10 %
 & 0.03 %
 & 16.33 %
 & 0.22 %
 & 26.68 %
 & 0.22 %
 & 40.97 %
 & 0.09 %
 & OOM & --\\
 & SeerAttention-R & 5.90 %
 & 0.05 %
 & 17.98 %
 & 0.32 %
 & 30.18 %
 & 0.31 %
 & 51.71 %
 & 0.39 %
 & 88.86 %
 & 8.58 %
\\
 & Janus-style & 4.24 %
 & 0.10 %
 & 12.03 %
 & 0.12 %
 & 20.25 %
 & 1.58 %
 & 26.55 %
 & 0.22 %
 & OOM & --\\
 & SparDA$^\dagger$ ($d=1$) & 14.05 %
 & 0.52 %
 & 50.99 %
 & 1.91 %
 & 86.72 %
 & 1.01 %
 & 103.21 %
 & 5.86 %
 & 115.36 %
 & 2.27 %
\\
 & SparDA$^\dagger$ ($d=2$) & 17.02 %
 & 1.19 %
 & 58.54 %
 & 8.38 %
 & 91.64 %
 & 0.40 %
 & 126.57 %
 & 0.26 %
 & 139.67 %
 & 0.33 %
\\
 & Post & 16.74 %
 & 0.33 %
 & 47.69 %
 & 2.94 %
 & 75.50 %
 & 2.02 %
 & 86.64 %
 & 1.18 %
 & 98.22 %
 & 4.13 %
\\
 & FA-KV M4 & 17.84 %
 & 0.06 %
 & 53.01 %
 & 2.69 %
 & 79.65 %
 & 1.83 %
 & 84.34 %
 & 1.38 %
 & 86.45 %
 & 0.69 %
\\
 & FA-KV M2 & 16.11 %
 & 1.16 %
 & 50.07 %
 & 2.05 %
 & 70.60 %
 & 4.40 %
 & 80.19 %
 & 0.45 %
 & 84.25 %
 & 2.61 %
\\
 & No I/O & 31.66 %
 & 4.96 %
 & 117.59 %
 & 14.47 %
 & 205.47 %
 & 3.27 %
 & 257.10 %
 & 0.27 %
 & 266.16 %
 & 0.10 %
\\
\bottomrule\end{tabular}}
\end{table}

%% file: tables/tab_a5_nvme_sensitivity.tex
\begin{table}[!htbp]
\paperTableStyle
\caption{\textbf{Cache warm-up policy and per-head LRU quota sensitivity (64K, $B=4$, FA-KV M4).} The top three rows fix 256 pages per head and layer; the bottom three use prefill scores for warm-up. Throughput is the mean $\pm$ sample SD over three trials. Both sweeps measured the 256-page prefill configuration separately. Per-step hit rates and read volumes were identical across all six trials, while throughput varied.}
\label{tab:tab_a5_nvme_sensitivity}
\fitTable{%
\begin{tabular}{@{}lrrrrr@{}}\toprule
Condition & Step-1 hit (\%) & Steady hit (\%) & MiB/step & Peak GiB & tok/s\\\midrule
Cold & 0.00 %
 & 74.26 %
 & 140.02 %
 & 19.38 %
 & 54.82 %
$\pm$
7.62 %
\\
Contiguous tail & 31.18 %
 & 74.26 %
 & 140.02 %
 & 19.38 %
 & 56.51 %
$\pm$
7.77 %
\\
Prefill scores & 79.31 %
 & 74.26 %
 & 140.02 %
 & 19.38 %
 & 59.30 %
$\pm$
5.47 %
\\
\midrule
128 pages & 58.31 %
 & 53.41 %
 & 253.48 %
 & 18.84 %
 & 48.59 %
$\pm$
0.84 %
\\
256 pages & 79.31 %
 & 74.26 %
 & 140.02 %
 & 19.38 %
 & 48.25 %
$\pm$
0.84 %
\\
512 pages & 89.16 %
 & 88.27 %
 & 63.79 %
 & 20.44 %
 & 59.12 %
$\pm$
9.39 %
\\
\bottomrule\end{tabular}}
\end{table}

%% file: tables/delay.tex
\begin{table}[!htbp]
\paperTableStyle
\caption{\textbf{Sensitivity to injected per-read latency (64K, $B=8$, FA-KV M4).} Mean step time (ms) across injected read delays, sessions and offloaded KV formats.}
\label{tab:delay}
\begin{tabular}{@{}lrrrr@{}}\toprule
Session, KV format & 0 $\mu$s & 50 $\mu$s & 100 $\mu$s & 150 $\mu$s\\\midrule
Session A, FP8 (4 KiB) & 86.68 %
 & 85.48 %
 & 93.52 %
 & 88.16 %
\\
Session A, BF16 (8 KiB) & 90.49 %
 & 93.34 %
 & 95.94 %
 & 98.39 %
\\
Session B, FP8 (4 KiB) & 90.21 %
 & 90.47 %
 & 91.28 %
 & --\\
\bottomrule\end{tabular}
\end{table}

%% file: tables/tab_a6_overhead_forensic.tex
\begin{table}[!htbp]
\paperTableStyle
\caption{\textbf{GPU-resident paged-GQA decoding microbenchmark on RTX 6000 Ada.} Peak memory and aggregate decoding throughput with approximately 4K input tokens and 128 timed decoding steps.}
\label{tab:tab_a6_overhead_forensic}
\begin{tabular}{@{}lrrr@{}}\toprule
Method & Batch $B$ & Peak GiB & Decode tok/s\\\midrule
MFlashKV-Post & 20 & 29.92 %
 & 281.24 %
\\
Frozen anchor (M4) & 24 & 32.67 %
 & 367.25 %
\\
FA-KV M4 (soft-probe runtime) & 24 & 32.67 %
 & 387.98 %
\\
\bottomrule\end{tabular}
\end{table}

%% file: tables/llama_transfer.tex
\begin{table}[!htbp]
\paperTableStyle[5pt]
\caption{\textbf{Retrieval and language modeling on frozen Llama-3.1-8B-Instruct.} NL and Spike are held-out recall metrics (\%). Retrieval scores (\%) use 50 prompts per task at 32K and 64K and 30 at 128K. 3UUID tests exact copying of three identifiers. Lower PG-19 perplexity is better.}
\label{tab:llama_transfer}
\fitTable{%
\begin{tabular}{@{}lrrrrrrrrrr@{}}\toprule
Method & \multicolumn{2}{c}{Recall} & 32K & \multicolumn{2}{c}{64K} & \multicolumn{2}{c}{128K} & \multicolumn{3}{c}{PG-19 perplexity}\\\cmidrule(lr){2-3}\cmidrule(lr){4-4}\cmidrule(lr){5-6}\cmidrule(lr){7-8}\cmidrule(lr){9-11} & NL & Spike & MK3 & MK3 & 3UUID & MK2 & CWE & 32K & 64K & 128K\\\midrule
Full KV & 100.00 %
 & 100.00 %
 & 98 %
 & 94 %
 & 60 %
 & 83.33 %
 & 1.67 %
 & 15.23 %
 & 14.27 %
 & 12.76 %
\\
Oracle & 70.46 %
 & 67.46 %
 & 96 %
 & 94 %
 & 60 %
 & 80.00 %
 & 2.67 %
 & 15.66 %
 & 15.01 %
 & 13.59 %
\\
\midrule
Quest$^\dagger$ & 55.39 %
 & 28.43 %
 & 96 %
 & 68 %
 & 32 %
 & 80.00 %
 & 1.33 %
 & 15.62 %
 & 14.98 %
 & 13.65 %
\\
MFlashKV-Post & 57.69 %
 & 41.41 %
 & 22 %
 & 0 %
 & 44 %
 & 6.67 %
 & 0.67 %
 & 15.68 %
 & 15.07 %
 & 13.72 %
\\
FA-KV M4 & 59.96 %
 & 41.44 %
 & 96 %
 & 80 %
 & 58 %
 & 30.00 %
 & 3.33 %
 & 15.70 %
 & 15.14 %
 & 13.66 %
\\
\bottomrule\end{tabular}}
\end{table}